%% file: arxiv.tex
\documentclass[10pt,twocolumn,letterpaper]{article}
\usepackage[pagenumbers]{cvpr} %
\newcommand{\arxivonly}[1]{#1}
\newcommand{\arxivlink}[2]{\begingroup\hypersetup{linkcolor=.}\hyperref[#1]{#2}\endgroup}
\input{preamble}

\usepackage{tikz} %
\usepackage{multirow} %
\definecolor{headlang}{HTML}{35679A}
\definecolor{headdino}{HTML}{78589F}
\definecolor{headinst}{HTML}{287467}
\newcommand{\headbadge}[2]{%
  \tikz[baseline=(tag.base)]{%
    \node[rounded corners=1.5pt, draw=#1!65, fill=#1!7,
      text=#1!80!black, line width=0.35pt,
      inner xsep=3.2pt, inner ysep=1.4pt,
      text height=1.25ex, text depth=0.15ex,
      font=\scriptsize\sffamily] (tag) {#2};}%
}
\newcommand{\langbadge}{\headbadge{headlang}{lang}}
\newcommand{\dinobadge}{\headbadge{headdino}{dino}}
\newcommand{\instbadge}{\headbadge{headinst}{inst}}
\definecolor{cvprblue}{rgb}{0.21,0.49,0.74}
\definecolor{tocblue}{HTML}{215FDB}
\usepackage[pagebackref,breaklinks,colorlinks,allcolors=cvprblue]{hyperref}
\def\confName{CVPR}
\def\confYear{2027}
\title{Chord: Unifying Gaussian Splat and Point Cloud Pretraining\newline
via Semantics and Instance Grouping}
\author{Yue Li$^{1}$ \quad Linning Xu$^{2}$ \quad Martin R. Oswald$^{3}$ \quad Theo Gevers$^{1}$\\
$^{1}$University of Amsterdam \quad $^{2}$The Chinese University of Hong Kong \quad $^{3}$Universit\"at St.~Gallen}
\newcommand{\mainEqFusion}{Eq.~\eqref{eq:fusion} of the main paper\xspace}
\newcommand{\mainEqMask}{Eq.~\eqref{eq:mask} of the main paper\xspace}
\newcommand{\mainEqTransfer}{Eq.~\eqref{eq:transfer} of the main paper\xspace}
\makeatletter
\patchcmd{\@maketitle}{\vskip .375in}{\vskip \dimexpr .375in-13.94pt-11.955pt\relax}{}%
  {\PackageError{arxiv}{The title spacing could not be adjusted}{Check \string\@maketitle in cvpr.sty.}}
\appto{\@maketitle}{\input{figures/teaser}}
\makeatother
\begin{document}

\maketitle
\addtocontents{toc}{\protect\setcounter{tocdepth}{0}}

\input{sec/0_abstract}
\input{sec/1_intro}

\input{sec/2_related_work}
\input{sec/3_method}
\input{sec/4_experiments}

\input{sec/5_discussion}

\input{sec/6_conclusion}

\pagebreak

\hyphenation{Embodied-Scan ARKit-Scenes Urban-Syn Real-Drive-Sim Hyper-sim Interior-GS Utonia Chorus Point-Group Point-INS} %
\maketitlesupplementary
\appendix
\addtocontents{toc}{\protect\setcounter{tocdepth}{2}}
\setcounter{equation}{0}
\setcounter{table}{0}
\setcounter{figure}{0}
\renewcommand{\theequation}{S\arabic{equation}}
\renewcommand{\thetable}{S\arabic{table}}
\renewcommand{\thefigure}{S\arabic{figure}}
\renewcommand{\theHequation}{S\arabic{equation}}
\renewcommand{\theHtable}{S\arabic{table}}
\renewcommand{\theHfigure}{S\arabic{figure}}
\noindent This supplement follows the order of the main paper.
Sec.~\ref{sec:supp-method} completes the Method with model and loss settings, Sec.~\ref{sec:supp-training} describes the training data and settings, Sec.~\ref{sec:supp-evaluation} gives the protocol of each experiment, and Sec.~\ref{sec:supp-discussion} discusses limitations.

{
\setcounter{tocdepth}{2}
\makeatletter\renewcommand*\l@subsection{\@dottedtocline{2}{1.5em}{2.6em}}\makeatother
\hypersetup{linktoc=all,linkcolor=tocblue}
\tableofcontents
}
\input{supp/A_method_details}
\input{supp/B_training}
\input{supp/C_evaluation_details}
\input{supp/D_discussion_limitations}

\input{sec/8_acknowledgments}

\input{sec/7_llm_usage}

{
    \small
    \bibliographystyle{ieeenat_fullname}
    \bibliography{main}
}
\end{document}

%% file: preamble.tex
\usepackage{booktabs}
\usepackage{multirow}

\newcommand{\ours}{Chord\xspace}
\providecommand{\arxivonly}[1]{}
\providecommand{\arxivlink}[2]{#2}
\newcommand{\exptablewidth}{\columnwidth}
\newcommand{\exptablewidthsmall}{0.9\columnwidth}

\AtBeginEnvironment{table}{\renewcommand{\arraystretch}{\exptablestretch}}
\AtBeginEnvironment{table*}{\renewcommand{\arraystretch}{\exptablestretch}}
\newcommand{\cmidrulefix}{-0.5\dimexpr\aboverulesep+\belowrulesep+\cmidrulewidth\relax}
\newcommand{\midhead}[2][4.6pt]{\raisebox{#1}[0pt][0pt]{#2}}

\newcommand{\boldparagraph}[1]{\vspace{0.1em}\noindent{\bf #1}}

\newcommand{\chorusmixDisplaySpacing}{%
  \setlength{\abovedisplayskip}{6pt plus 2pt minus 1pt}%
  \setlength{\belowdisplayskip}{6pt plus 2pt minus 1pt}%
  \setlength{\abovedisplayshortskip}{6pt plus 2pt minus 1pt}%
  \setlength{\belowdisplayshortskip}{6pt plus 2pt minus 1pt}%
}
\chorusmixDisplaySpacing
\appto{\normalsize}{\chorusmixDisplaySpacing}

%% file: figures/teaser.tex
\noindent\begin{minipage}{\textwidth}
  \captionsetup{type=figure}
  \centering
  \vspace{-4mm}
  \includegraphics[width=\linewidth]{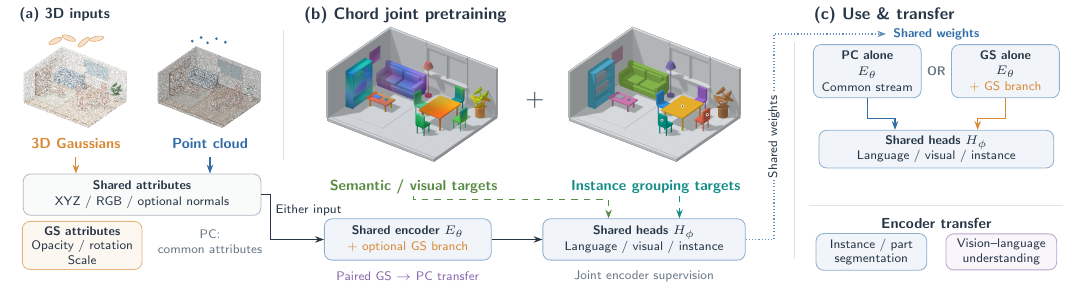}
  \caption{\textbf{\ours jointly learns semantics and instance grouping across Gaussian splats and point clouds.} It combines a common encoder with a Gaussian-specific stream, and shared heads predict language-aligned features, visual features, and promptable instance masks. Image-derived features and 3D instance annotations both supervise the encoder, with each source contributing its available targets. The encoder's features transfer to downstream instance and functional-part segmentation and 3D vision-language tasks.}
  \label{fig:teaser}
\end{minipage}\par
\vspace{1.2em}

%% file: sec/0_abstract.tex
\begin{abstract}
We introduce \ours, a joint pretraining framework that learns semantic features from image foundation models together with explicit 3D instance grouping across Gaussian splats and point clouds.
The encoder combines a common attribute stream with a Gaussian-specific stream and learns from heterogeneous real and synthetic data using the supervision available from each source. 
Inference is feed-forward on either representation alone.
With joint pretraining, the instance head leads seven of eight promptable point-cloud segmentation tasks, and the language head leads all four open-vocabulary segmentation benchmarks.
Ablations show that the joint model achieves language and instance performance comparable to models trained with either objective alone.
Beyond the pretrained heads, the encoder's features improve downstream instance and functional-part segmentation and 3D vision-language understanding.
\arxivonly{Our code and model will be released on the \href{https://unique1i.github.io/Chord/}{project page}.}

\end{abstract}

%% file: sec/1_intro.tex
\section{Introduction}
\label{sec:intro}

Building general-purpose 3D encoders calls for learning across representations, data sources, and tasks. Pretraining can draw on complementary supervision: image foundation models provide semantic and visual knowledge, while 3D instance annotations specify which samples belong to the same object. \emph{Can a single encoder learn both forms of knowledge jointly across different 3D representations?} We study this question with Gaussian splats~\cite{kerbl2023gaussian} and point clouds, using the supervision available from each source while supporting either representation alone at inference.

Recent works have broadened the scope of 3D pretraining. Concerto~\cite{zhang2025concerto} and Utonia~\cite{zhang2026utonia} combine image-derived supervision with 3D self-supervision, while concurrent VINO~\cite{kruse2026vino} constructs image-derived targets consistent across views. SceneSplat~\cite{li2025scenesplat} and Chorus~\cite{li2026chorus} distill image-model knowledge into Gaussian encoders; Chorus also trains a separate point encoder, and UniGS~\cite{li2025unigs} aligns Gaussian object embeddings with images and text.
These advances broaden 3D pretraining across data and representations, while leaving instance membership largely implicit in the learned features. Two adjacent chairs may have similar semantic features, yet a point
prompt on one should return a mask for that chair alone.
This motivates jointly training image-feature prediction and
instance-mask prediction in a shared 3D encoder while accommodating different representations and supervision sources.

We introduce \ours, which pursues this goal through joint pretraining on Gaussian splats and point clouds. A shared encoder learns language-aligned and visual feature prediction from image foundation models~\cite{tschannen2025siglip2,simeoni2025dinov3}, together with class-agnostic, promptable instance-mask prediction from 3D annotations. Both forms of supervision update the encoder, training
its features to support semantic prediction and instance grouping. We also train with strong 3D rotations to encourage consistent features across input orientations. Feed-forward inference takes either representation alone. The learned encoder features transfer to downstream segmentation and vision-language tasks.

Realizing this joint pretraining requires handling differences in both inputs and supervision. 
\ours combines a common encoder for shared geometric and color
attributes with a Gaussian-specific stream.
For paired observations, we transfer image-derived supervision
from Gaussians to points through their matching annotated groups,
without requiring one-to-one correspondences.
Each source contributes its available targets, allowing datasets
with image features, instance annotations, or both to train
the shared encoder. Our joint training stage combines 17 real and synthetic sources covering object, indoor, street, urban, and forest scenes. Sources also differ in what counts as one instance, so we condition the prediction heads on source identity during training. We also train the heads without this conditioning, so inference needs no dataset identifier.

Our experiments examine both the pretrained heads and the transfer of encoder features.
The instance head leads seven of eight one-click evaluation settings across indoor and driving point clouds, including a 7.2\% IoU@1 gain over SNAP-C~\cite{gupta2026snap} on Waymo single scans.
For open-vocabulary semantic segmentation, the jointly trained model scores highest on all four benchmarks, including a 6.0\% foreground mIoU gain over Chorus~\cite{li2026chorus} on ScanNet++.
Ablations show that joint training largely retains language and instance performance relative to training these capabilities separately.
Under random 3D rotations, \ours maintains stable semantic predictions and leads same-instance retrieval on all three datasets, with R@1 gains of at least 31.8\% over baselines.
We also demonstrate encoder feature transfer to instance and functional-part segmentation, while frozen encoder features support 3D grounding and question answering tasks.

Our main contributions are:
\begin{itemize}
    \item A shared 3D scene encoder jointly pretrained on Gaussian splats and point clouds, retaining Gaussian-specific attributes and supporting either input independently.
    \item Joint pretraining of image-derived features and promptable instance grouping across heterogeneous sources, using the supervision each provides.
    \item Evidence that semantic and instance objectives can be learned together, yielding features that transfer across tasks and preserve instance identity more reliably under 3D rotations.
\end{itemize}

%% file: sec/2_related_work.tex
\section{Related Work}
\label{sec:related}

\boldparagraph{Gaussian and point-cloud pretraining.}
SceneSplat~\cite{li2025scenesplat} and Chorus~\cite{li2026chorus}
learn feed-forward Gaussian scene encoders from image-model targets;
Chorus also trains a separate point-compatible variant on
Gaussian-derived inputs.
CLIP-GS~\cite{jiao2025clipgs} and UniGS~\cite{li2025unigs} align
Gaussian object embeddings with images and text; UniGS also studies
mixed training with point clouds on object data.
Point-cloud pretraining spans 3D
self-supervision~\cite{xie2020pointcontrast,zhang2021depthcontrast,wu2023msc,wu2025sonata}
and image-derived supervision~\cite{peng2023openscene,knaebel2026ditr}.
Concerto~\cite{zhang2025concerto} combines 3D self-distillation with
2D--3D joint embedding; Utonia~\cite{zhang2026utonia} extends shared
encoding across point-cloud domains.
Concurrent VINO~\cite{kruse2026vino} constructs image-derived targets that are consistent across views.
Gaussians also support training point encoders through
rendering~\cite{wang2025unipre3d} or pointwise attribute
transfer~\cite{song2026g2p}.
In contrast, we jointly pretrain a shared 3D scene encoder on Gaussian splats and
point clouds, enabling inference with either representation alone.

\boldparagraph{Instance grouping and promptable segmentation.}
Gaussian Grouping~\cite{ye2024grouping},
OpenGaussian~\cite{wu2024opengaussian}, and SAGA~\cite{cen2025saga}
learn instance or affinity features within individual scenes.
Chorus~\cite{li2026chorus} regularizes encoder features with instance
labels, while PointINS~\cite{yang2026pointins} uses self-supervised offset learning with spatial clustering.
OpenMask3D~\cite{takmaz2023openmask3d} associates class-agnostic
proposals with multi-view image features;
Mosaic3D~\cite{lee2025mosaic3d} trains a language-aligned encoder
on mask-text pairs collected using image models, then adds a mask decoder.
For interactive 3D segmentation~\cite{yue2024agile3d,simonelli2025easy3d},
Point-SAM~\cite{zhou2024pointsam} uses object and part targets from
SAM~\cite{kirillov2023sam}, and SNAP~\cite{gupta2026snap} combines spatial
prompting and mask-level language alignment across domains.
These models treat prompted masks as the end task. We use 3D instance annotations, jointly with language-aligned and visual
targets from image models, to pretrain a reusable encoder.

\boldparagraph{Multi-dataset training.}
Point Prompt Training~\cite{wu2024ppt} conditions encoder
normalization on the dataset and unifies label spaces via class-name
embeddings; SNAP~\cite{gupta2026snap} likewise normalizes encoder
features per domain.
M3Net~\cite{liu2024m3net} aligns data, feature, and label spaces
across LiDAR datasets for panoptic segmentation.
Point-MoE~\cite{chen2026pointmoe} learns sparse expert routing without
dataset identities during training or inference.
We combine Gaussian splat and point cloud datasets spanning objects
and indoor, outdoor, and forest scenes.
To accommodate different instance conventions while keeping the
encoder focused on shared 3D structure, we confine source conditioning
to prediction heads.

%% file: sec/3_method.tex
\section{Method}
\label{sec:method}

\begin{figure*}[t]
\centering
\includegraphics[width=\linewidth]{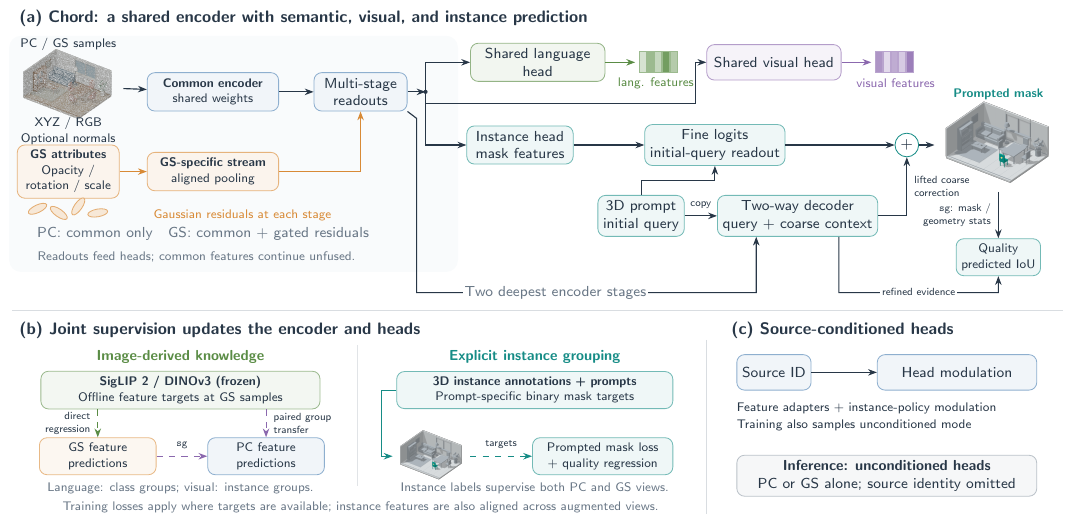}
\caption{\textbf{Overview of \ours.}
(a) A common encoder processes Gaussian splats (GS) or point clouds
(PC), with a GS-specific stream adding gated residuals to multi-stage
readouts. The heads predict language and visual features and prompted
instance masks.
(b) SigLIP~2 and DINOv3 supervise GS features. Their supervision
transfers to paired PCs through semantic-class and instance groups. Instance annotations supervise masks in both representations,
while instance features are aligned across augmented views.
(c) Training uses source-conditioned and unconditioned heads, while inference uses unconditioned heads with either representation alone.}
\label{fig:method_pipeline}
\end{figure*}

\ours jointly pretrains a shared 3D encoder on Gaussian splats (GS) and point clouds (PC) with two forms of supervision: promptable instance masks from 3D annotations, and language-aligned and visual features from image foundation models (Figure~\ref{fig:method_pipeline}).
Sec.~\ref{sec:encoding} describes the encoder, with its common and GS-specific streams.
Sec.~\ref{sec:instance} presents promptable instance pretraining.
Sec.~\ref{sec:image-features} covers image-feature supervision and its GS-to-PC transfer.
Sec.~\ref{sec:sources} explains how heterogeneous sources are trained together, with source conditioning confined to the prediction heads.

\subsection{Unified scene encoding}
\label{sec:encoding}
\ours combines a common encoder for the attributes shared by GS and PC with a GS-specific stream for the Gaussian-only attributes (Figure~\ref{fig:method_pipeline}(a)).
Let $G$ and $P$ denote a GS and a PC observation, each encoded independently even when both cover the same scene region.
Both provide positions, with colors and normals where available, and missing ones are set to zero.
These shared attributes pass through the common encoder with the same weights for either representation, and the GS-specific stream additionally takes the opacity, rotation, and scale of each Gaussian.
PC input uses the common encoder alone, as does downstream transfer.

\boldparagraph{Two streams.}
The common encoder is a hierarchical Point Transformer V3~\cite{wu2024ptv3} with the rotary positional encoding of Utonia~\cite{zhang2026utonia}.
It pools the input samples into progressively coarser tokens over several stages.
For GS input, the GS-specific stream follows the same hierarchical transformer design with fewer channels.
It reuses the Gaussian centers and pooling assignments of the common encoder, so each of its tokens pairs with the common-encoder token that summarizes the same group of Gaussians.

\boldparagraph{Gaussian residual readouts.}
We call the feature that each encoder stage supplies to the heads its readout.
With GS input, it combines the common feature with a gated Gaussian residual.
For token $t$ at stage $l$, with common and Gaussian features $\mathbf{c}_{lt}$ and $\mathbf{g}_{lt}$,
\begin{equation}
\begin{aligned}
 w_{lt}
   &= \sigma\!\left(
        \psi_l([\hat{\mathbf{c}}_{lt};\hat{\mathbf{g}}_{lt}])
      \right),\\
 \mathbf{f}_{lt}
   &= \mathbf{c}_{lt}
      + \alpha_l\,w_{lt}\,\phi_l(\hat{\mathbf{g}}_{lt}),
\end{aligned}
\label{eq:fusion}
\end{equation}
where hats denote layer normalization, $[\cdot;\cdot]$ concatenation, and $\sigma$ the sigmoid.
The linear layer $\psi_l$ gives a scalar gate $w_{lt}$, which weights the Gaussian residual in the token's readout.
Because the GS-specific stream has fewer channels, the linear layer $\phi_l$ projects the Gaussian feature to the dimension of $\mathbf{c}_{lt}$ so that the two can be added, and $\alpha_l$ is a learned scale.
The heads use the readout $\mathbf{f}_{lt}$, while $\mathbf{c}_{lt}$ feeds the next stage of the common encoder.
With PC input, the readout is the common feature itself, \ie, $\mathbf{f}_{lt}=\mathbf{c}_{lt}$.

\boldparagraph{Dense descriptors and heads.}
The heads need one feature per input sample. Each input sample $i$ maps to one token at every encoder stage, and concatenating the corresponding readouts gives its dense descriptor $\mathbf{z}_i$.
Heads shared by GS and PC map $\mathbf{z}_i$ to mask features $\mathbf{m}_i=H_{\rm inst}(\mathbf{z}_i)$ and to language and visual features $\mathbf{y}_i^h=H_h(\mathbf{z}_i)$, $h\in\{\mathrm{lang},\mathrm{vis}\}$.

\subsection{Promptable instance pretraining}
\label{sec:instance}
Image-derived features leave instance membership implicit.
We make it an explicit pretraining task: class-agnostic, prompted mask prediction, supervised by 3D instance annotations on GS and PC alike.
Let $k_i$ be the instance ID of sample $i$.
A point prompt $j$ selects one sample $p_j$ on an annotated instance, which we call its seed.
The target mask of prompt $j$ marks every sample $i$ that shares the seed's instance, $M_{ij}=\mathbf{1}[k_i=k_{p_j}]$.
Most training prompts are such single points, and prompts with added background points or a bounding box share the same target.

\boldparagraph{Fine prediction with coarse correction.}
Mask prediction combines dense mask features, which retain per-sample detail, with a coarse two-way decoder that supplies prompt-dependent scene context.
For a point prompt, the query $\mathbf{u}_j$ is formed from the mask feature at the seed, $\mathbf{m}_{p_j}$, with prompt-type and position embeddings.
We fuse the readouts of the two deepest stages into coarse context tokens.
Two-way attention blocks~\cite{kirillov2023sam} then update the query and the context together, yielding a refined query $\mathbf{u}'_j$ and prompt-dependent context $\mathbf{v}'_{tj}$.
With $t(i)$ the context token that sample $i$ maps to, the mask logit is
\begin{equation}
 \ell_{ij}=\tau\cos(\mathbf{m}_i,\mathbf{u}_j)+b
   +\eta\,\tau\cos(\mathbf{v}'_{t(i)j},\mathbf{u}'_j),
 \label{eq:mask}
\end{equation}
where $\tau$, $b$, and $\eta$ are learned scalars for the logit scale, the bias, and the weight of the coarse correction, and $\sigma(\ell_{ij})$ is the mask probability.
The fine term compares each sample's mask feature with the initial, seed-derived query, so the mask loss trains the dense mask features directly for instance membership.
The refined query enters only through the coarse term, which adds scene context.

\boldparagraph{Mask and quality supervision.}
We supervise $\sigma(\ell_{ij})$ against $M_{ij}$ with binary cross-entropy, Dice~\cite{milletari2016vnet}, and focal~\cite{lin2017focal} losses.
A quality head regresses the IoU between the thresholded mask and its target from the refined query and context, together with statistics of the predicted mask and its geometry.
At inference, this score ranks the masks obtained from different prompts.

\boldparagraph{Instance consistency across views.}
During training, each observation is encoded as a weak and a strong view: weak views combine broad yaw with mild roll and pitch, while strong views rotate broadly about all three axes.
For each annotated instance present in both views, we minimize the cosine distance between its mean mask features in the two views, separately for GS and PC.
The mask loss teaches instance grouping within a view, while this term encourages the instance features to agree across random orientations.

\subsection{Image features and GS-to-PC transfer}
\label{sec:image-features}
\boldparagraph{Direct supervision on Gaussians.}
The language and visual heads predict SigLIP~2~\cite{tschannen2025siglip2} and DINOv3~\cite{simeoni2025dinov3} features lifted to Gaussians offline, for which we adapt VALA~\cite{wang2025vala}.
Following Chorus~\cite{li2026chorus}, each head is trained at the Gaussians that have a valid target by direct regression with cosine and smooth-$L_1$ losses, and the language head adds a contrastive loss over semantic classes.

\boldparagraph{Grouped transfer to point clouds.}
PCs carry no stored image feature targets.
When a PC is paired with a GS observation, we transfer the supervision through annotation groups that the two share.
Language features are aggregated by semantic class, as in the contrastive loss above, so a group may span several chairs.
Visual features are aggregated by instance, such as the points and the Gaussians of one annotated chair, which retains object-specific appearance.
For head $h$ and group $g$, let $\overline{\mathbf y}_{P,g}^h$, $\overline{\mathbf y}_{G,g}^h$, and $\overline{\mathbf t}_{G,g}^h$ be the means of the PC predictions, the GS predictions, and the stored GS targets over the group.
The PC prediction learns from a fixed and a predicted target:
\begin{equation}
\begin{aligned}
 \mathcal L_{\mathrm{fixed},g}^h
   &=D\!\left(\overline{\mathbf y}_{P,g}^h,
              \overline{\mathbf t}_{G,g}^h\right),\\
 \mathcal L_{\mathrm{pred},g}^h
   &=D\!\left(\overline{\mathbf y}_{P,g}^h,
              \operatorname{sg}(\overline{\mathbf y}_{G,g}^h)\right),
\end{aligned}
\label{eq:transfer}
\end{equation}
where $D$ adds cosine distance and smooth-$L_1$ loss between the $\ell_2$-normalized means, and $\operatorname{sg}$ stops gradients.
The fixed term carries the stored teacher features to the PC, while the predicted term aligns the PC with the model's GS output and also covers groups without stored targets.
Both need only shared group identities, without point-to-Gaussian correspondences.
Instance annotations thus serve three roles: they supervise masks, link instance features across views, and define the groups for visual transfer.

\subsection{Training across heterogeneous sources}
\label{sec:sources}
Our sources differ in representation, available supervision, and annotation conventions.
Each one activates the objectives that its data support: GS scenes with lifted features train the language and visual heads, instance annotations train the instance task in whichever representation carries them, and paired scenes add GS-to-PC transfer.
For selected sources with partial instance labels, unlabeled samples are excluded from the mask loss instead of being counted as background.
All objectives update the shared encoder, and Sec.~\ref{sec:experiments} gives the staged schedule.

\boldparagraph{Source conditioning in the heads.}
Even class-agnostic masks depend on what a source labels as one instance, and the lifted teacher targets vary across sources as well.
We want the encoder to learn the 3D structure shared across sources and the heads to accommodate these differences.
Only the prediction heads therefore depend on the source identity $d$, through a residual affine modulation $\mathbf x\mapsto\mathbf x+\boldsymbol\gamma_d\odot\mathbf x+\boldsymbol\beta_d$, and the encoder never receives $d$.
In the instance decoder, the coefficients are predicted from a learned source embedding~\cite{perez2018film} and modulate the prompt query, the two-way blocks, and the quality head.
For the language and visual heads, a per-source output adapter $A_d^h$ of the same form applies wherever a prediction is compared with a stored teacher target: in direct regression, and on the PC mean of the fixed term in Eq.~\eqref{eq:transfer}.
Losses that compare two predictions use unadapted outputs.

\boldparagraph{Unconditioned training and inference.}
During training, we randomly drop the source identity by zeroing $\boldsymbol\gamma_d$ and $\boldsymbol\beta_d$, so the same heads also learn to predict without it.
Inference is feed-forward and uses this unconditioned mode.
A PC passes through the common encoder, and a GS observation additionally uses its Gaussian attributes.
No source identity, paired observation, annotation, or stored target is required.
For automatic instance segmentation, spatially sampled seeds serve as prompts, and the quality scores rank the resulting masks before suppression.
For downstream tasks, the common encoder is extracted and combined with new heads.
The supplement gives the remaining \arxivlink{sec:supp-method}{implementation settings} and the \arxivlink{sec:supp-transfer}{GS-to-PC transfer details}.

%% file: sec/4_experiments.tex
\section{Experiments}
\label{sec:experiments}

\input{sec/4_experiments/4_0_setup}

\input{sec/4_experiments/4_1_promptable_instance}

\input{sec/4_experiments/4_5_forest_instance}

\input{sec/4_experiments/4_2_open_vocab_semseg}

\input{sec/4_experiments/4_3_encoder_transfer}

\input{sec/4_experiments/4_4_data_efficiency}

\input{sec/4_experiments/4_4_scenefun3d_transfer}

\input{sec/4_experiments/4_6_video3d}

\input{sec/4_experiments/4_7_grouped_ablations}

\subsection{Additional analyses}
\label{sec:additional_analyses}
\input{sec/4_experiments/4_8_rotation_robustness}

\input{sec/4_experiments/4_8_agentic_instance}

%% file: sec/4_experiments/4_0_setup.tex
\boldparagraph{Training data and schedule.}
Our joint training mixture contains 17 sources spanning object, indoor, street, urban, and forest scenes: Syn4D~\cite{jiang2026syn4d}, ARKitScenes~\cite{baruch2021arkitscenes}, ScanNet~\cite{dai2017scannet}, ScanNet++~\cite{yeshwanth2023scannetpp}, Matterport3D~\cite{chang2017matterport3d}, HM3D~\cite{ramakrishnan2021hm3d}, InteriorGS~\cite{miao2026towards}, HSSD~\cite{khanna2024hssd}, Hypersim~\cite{roberts2021hypersim}, Replica~\cite{straub2019replica}, SAGE-10k~\cite{xia2026sage}, DL3DV~\cite{ling2024dl3dv}, UrbanSyn~\cite{gomez2025urbansyn}, RealDriveSim~\cite{jadon2025realdrivesim}, Paris-Lille-3D~\cite{roynard2018parislille3d}, WHU-Urban3D~\cite{han2024whuurban3d}, and FOR-instanceV2~\cite{xiang2025forestformer3d}.
We initialize the common encoder from Utonia~\cite{zhang2026utonia} and first optimize the encoder and instance head using instance supervision.
We then jointly train all heads and the encoder, gradually activating image-feature supervision and GS-to-PC transfer.

\boldparagraph{Baselines.}
For the instance head, we compare with Point-SAM~\cite{zhou2024pointsam}, Easy3D~\cite{simonelli2025easy3d}, and SNAP-C~\cite{gupta2026snap} on promptable segmentation, and with the forest-specialized ForestFormer3D~\cite{xiang2025forestformer3d} on tree segmentation.
For the language head, we compare with Mosaic3D~\cite{lee2025mosaic3d}, SceneSplat~\cite{li2025scenesplat}, and Chorus~\cite{li2026chorus} on open-vocabulary semantic segmentation.
For encoder transfer, the baselines are Utonia~\cite{zhang2026utonia}, Volt~\cite{yilmaz2026volt}, Chorus~\cite{li2026chorus}, and PointINS~\cite{yang2026pointins}.
Chorus and Utonia also serve as encoder baselines for vision-language transfer and cross-rotation retrieval.
The supplement gives the remaining \arxivlink{sec:supp-training}{training settings} and the \arxivlink{sec:supp-evaluation}{evaluation protocol} of each experiment.

%% file: sec/4_experiments/4_1_promptable_instance.tex
\subsection{Promptable 3D instance segmentation}
\label{sec:promptable-instance}
We test the instance head against these dedicated promptable segmentation methods on indoor~\cite{dai2017scannet,yeshwanth2023scannetpp,armeni2016s3dis} and driving~\cite{liao2022kitti360,sun2020waymo} point clouds, running their released checkpoints with the same single foreground click and scoring.

\ours scores highest in seven of the eight settings (Table~\ref{tab:promptable_instance}).
For segmentation training, every method uses ScanNet, only ours uses ScanNet++, and none uses S3DIS, KITTI-360, or Waymo.
\ours leads SNAP-C by 4.74\% on ScanNet and Easy3D by more than 2\% on S3DIS, with its largest indoor margin on ScanNet++ (56.41 vs.\ 44.69).

For driving scenes, SNAP-C is trained on real automotive LiDAR~\cite{gupta2026snap}, whereas our mixture contains simulated driving scenes and real urban LiDAR.
\ours leads on KITTI-360 crops, static full clouds, and Waymo single scans (76.33 vs.\ 69.15), but trails SNAP-C on KITTI-360 single scans (77.28 vs.\ 79.69), the setting closest to SNAP-C's SemanticKITTI training.
Overall, the jointly trained instance head is competitive with dedicated promptable models across indoor and outdoor scenes.
Scene encoding takes 1.45\,s and mask decoding 5.2\,ms per click (Table~\ref{tab:runtime}).
\input{tables/promptable_instance}
\input{tables/runtime}

%% file: tables/promptable_instance.tex
\begin{table}[t]
\centering
\small
\setlength{\tabcolsep}{2pt}
\begin{tabular*}{\exptablewidth}{@{\extracolsep{\fill}}llcccc@{}}
\toprule
\midhead{Dataset} & \midhead{Input} & \midhead{Point-SAM} & \midhead{Easy3D} & \midhead{SNAP-C} & \shortstack{\ours\\(ours)} \\
\midrule
\multicolumn{2}{@{}l}{ScanNet}
  & 50.88 & 69.34 & 69.80 & \textbf{74.54} \\
\multicolumn{2}{@{}l}{ScanNet++}
  & 13.39 & 44.69 & 44.55 & \textbf{56.41} \\
\addlinespace[3pt]
\multirow{2}{*}{S3DIS}
  & crops & 45.00 & 60.44 & 55.87 & \textbf{62.97} \\
  & full  & 35.60 & 59.82 & 53.86 & \textbf{61.87} \\
\midrule
\multirow{3}{*}{KITTI-360}
  & crops       & 59.81 & 47.94 & 65.55 & \textbf{70.85} \\
  & static full & 2.19  & 2.81  & 35.81 & \textbf{42.67} \\
  & single scan & 11.17 & 15.81 & \textbf{79.69} & 77.28 \\
\addlinespace[3pt]
Waymo
  & single scan & 12.84 & 7.63 & 69.15 & \textbf{76.33} \\
\bottomrule
\end{tabular*}
\caption{\textbf{Promptable 3D instance segmentation.}
Object-average IoU@1 (\%) from one foreground click. \ours leads in seven of the eight settings.
ScanNet, ScanNet++, and Waymo use validation scenes, S3DIS Area 5, and KITTI-360 validation windows.}
\label{tab:promptable_instance}
\end{table}

%% file: tables/runtime.tex
\begin{table}[t]
\centering
\small
\setlength{\tabcolsep}{2pt}
\begin{tabular*}{\exptablewidthsmall}{@{\extracolsep{\fill}}ccc@{}}
\toprule
Scene encoding & Mask decoding & Automatic segmentation \\
\midrule
1.45\,s/scene & 5.2\,ms/click & 5.2\,s/scene \\
\bottomrule
\end{tabular*}
\caption{\textbf{Inference runtime on ScanNet++.}
Mean over 50 validation scenes on one H100 GPU. Automatic uses 4,096 seeds.}
\label{tab:runtime}
\end{table}

%% file: sec/4_experiments/4_5_forest_instance.tex
\subsection{Individual tree segmentation}
\label{sec:forest-instance}
We also test automatic segmentation with the instance head on the intertwined geometry of full trees.
On the 29 FOR-instanceV2 test scenes~\cite{xiang2025forestformer3d}, containing 1,744 trees, \ours reaches 85.1 F1 against 84.0 for ForestFormer3D under the same scoring at the original points (Table~\ref{tab:forest_instance}).
Recall is higher (82.1 vs.\ 76.9) and precision lower (88.2 vs.\ 92.5).

Forest data account for just 4.8\% of the items sampled during joint training.
Our instance head adds 2.80M parameters to the shared encoder, whereas ForestFormer3D's query decoder alone contains 6.54M, excluding its encoder and query-selection heads.
The same instance head used for indoor objects thus remains competitive on full trees against a forest-specialized model.
\input{tables/forest_instance}

%% file: tables/forest_instance.tex
\begin{table}[t]
\centering
\small
\setlength{\tabcolsep}{2pt}
\begin{tabular*}{\exptablewidthsmall}{@{\extracolsep{\fill}}lcccc@{}}
\toprule
Method & Prec. & Rec. & F1 & Cov. \\
\midrule
ForestFormer3D$^\dagger$ & \textbf{92.5} & 76.9 & 84.0 & 82.0 \\
\ours{} (ours) & 88.2 & \textbf{82.1} & \textbf{85.1} & \textbf{82.1} \\
\bottomrule
\end{tabular*}
\caption{\textbf{Individual tree segmentation on FOR-instanceV2.}
\ours improves recall and pooled F1, with lower precision.
Scores (\%) on all 29 test scenes, scored at the original points.
$^\dagger$Based on the released ForestFormer3D checkpoint~\cite{xiang2025forestformer3d}.}
\label{tab:forest_instance}
\end{table}

%% file: sec/4_experiments/4_2_open_vocab_semseg.tex
\subsection{Open-vocabulary semantic segmentation}
\label{sec:open_vocab_semseg}

We evaluate the language head on GS inputs, reporting foreground mIoU (excluding wall, floor, and ceiling) on ScanNet200, Matterport3D, ScanNet++, and InteriorGS (Table~\ref{tab:open_vocab_semseg}).
At inference, masks from the instance head refine the predicted labels, as detailed in \arxivlink{sec:supp-open-vocab}{the supplement}.
For comparison with SceneSplat and Chorus, we include a three-source model trained on ScanNet, ScanNet++, and Matterport3D.
Our full model uses the 17-source training mixture, which also includes InteriorGS.
The three-source model improves over Chorus on three benchmarks, including a 4.54\% gain on ScanNet++, but scores lower on InteriorGS.
The full model scores highest on all four benchmarks, with a 6.00\% gain over Chorus on ScanNet++.

\input{tables/open_vocab_semseg}

%% file: tables/open_vocab_semseg.tex
\begin{table}[t]
\centering
\small
\setlength{\tabcolsep}{2pt}
\begin{tabular*}{\exptablewidth}{@{\extracolsep{\fill}}lrrrr@{}}
\toprule
Method & SN200 & MP3D & SN++ & InteriorGS \\
\midrule
Mosaic3D~\cite{lee2025mosaic3d} & 15.70 & 13.10 & 18.00 & 9.40 \\
SceneSplat~\cite{li2025scenesplat} & 22.50 & 14.00 & 28.60 & 10.00 \\
Chorus~\cite{li2026chorus} & 24.60 & 18.70 & 29.60 & 15.70 \\
\midrule
\ours{} (ours, 3 sources) & 24.82 & 19.25 & 34.14 & 13.72 \\
\ours{} (ours, full) & \textbf{25.33} & \textbf{21.57} & \textbf{35.60} & \textbf{24.90} \\
\bottomrule
\end{tabular*}
\caption{\textbf{Open-vocabulary semantic segmentation.}
Foreground mIoU (\%). Our full model leads on all four benchmarks.
SN: ScanNet; MP3D: Matterport3D.
Baseline results are from~\cite{li2026chorus}.}
\label{tab:open_vocab_semseg}
\end{table}

%% file: sec/4_experiments/4_3_encoder_transfer.tex
\subsection{Encoder transfer to instance segmentation}
\label{sec:encoder-transfer}
\arxivonly{\looseness=-1}%
We transfer the common encoder to SPFormer~\cite{sun2023spformer} and PointGroup~\cite{jiang2020pointgroup} for supervised instance segmentation.
Our SPFormer baseline runs initialize Utonia, Volt-B, and Chorus from their released pretrained checkpoints and finetune the encoder and segmentation head together.
Table~\ref{tab:spformer_transfer} reports validation AP$_{50}$ on ScanNet~\cite{dai2017scannet}, ScanNet200~\cite{rozenberszki2022scannet200}, and ScanNet++~\cite{yeshwanth2023scannetpp}.
\ours scores highest on all three, reaching 49.20 on ScanNet200 against 47.02 for our Volt-B run.\arxivonly{\hfill\break}
\input{tables/spformer_transfer}

PointINS~\cite{yang2026pointins} has no released checkpoints, so we compare with its published scores using its PointGroup protocol (Table~\ref{tab:pointgroup_transfer}).
This older pipeline yields lower absolute scores here, so we present it separately from SPFormer.
\ours leads linear and decoder probing on both datasets and finetuning on ScanNet, while PointINS retains a 0.51\% advantage for ScanNet200 finetuning.
The probe results show that useful instance information can be read directly from the frozen encoder, which supports its reuse in downstream models beyond our own mask head.
\input{tables/pointgroup_transfer}

%% file: tables/spformer_transfer.tex
\begin{table}[t]
\centering
\small
\setlength{\tabcolsep}{2pt}
\begin{tabular*}{\exptablewidthsmall}{@{\extracolsep{\fill}}lccc@{}}
\toprule
\midhead{Encoder} & \shortstack{ScanNet\\val} & \shortstack{ScanNet200\\val} & \shortstack{ScanNet++\\val} \\
\midrule
Utonia & 69.59 & 36.52 & 52.73 \\
Volt-B & 76.06 & 47.02 & 52.40 \\
Chorus & 75.69 & 43.09 & 54.15 \\
\ours{} (ours) & \textbf{80.38} & \textbf{49.20} & \textbf{58.80} \\
\bottomrule
\end{tabular*}
\caption{\textbf{Encoder transfer with SPFormer.}
\ours leads all three benchmarks after finetuning each encoder with a new SPFormer head.
Validation AP$_{50}$ (\%). All rows are our runs, with baselines initialized from their released pretrained checkpoints.}
\label{tab:spformer_transfer}
\end{table}

%% file: tables/pointgroup_transfer.tex
\begin{table}[t]
\centering
\small
\setlength{\tabcolsep}{2pt}
\begin{tabular*}{\exptablewidth}{@{\extracolsep{\fill}}lcccc@{}}
\toprule
& \multicolumn{2}{c}{ScanNet val} & \multicolumn{2}{c}{ScanNet200 val} \\
\cmidrule(lr){2-3}\cmidrule(l){4-5}
\midhead[10.6pt]{Protocol} & \midhead{PointINS$^\dagger$} & \shortstack{\ours\\(ours)} & \midhead{PointINS$^\dagger$} & \shortstack{\ours\\(ours)} \\
\midrule
Linear probing & 57.60 & \textbf{57.83} & 24.90 & \textbf{27.28} \\
Decoder probing & 62.50 & \textbf{64.23} & 32.20 & \textbf{32.43} \\
Finetuning & 63.70 & \textbf{64.84} & \textbf{34.80} & 34.29 \\
\bottomrule
\end{tabular*}
\caption{\textbf{Encoder transfer with PointGroup.}
With the encoder frozen, \ours leads linear and decoder probing on both datasets.
Validation AP$_{50}$ (\%).
$^\dagger$Published PointINS results~\cite{yang2026pointins}, with ScanNet linear probing from its joint-indoor model.}
\label{tab:pointgroup_transfer}
\end{table}

%% file: sec/4_experiments/4_4_data_efficiency.tex
\subsection{Data-efficient semantic segmentation}
\label{sec:data-efficiency}
We next evaluate encoder feature transfer to semantic segmentation in the low-data regime.
The ScanNet data-efficient splits~\cite{hou2021csc} limit either the training scenes or the labeled points per scene, and we compare our ScanNet-pretrained encoder with Chorus and Utonia under linear probing and finetuning (Table~\ref{tab:data_efficiency}).
\ours improves on Chorus in all 16 settings, by 0.4--7.0\% mIoU.
With 1\% and 20\% of the training scenes, it is within 0.5\% mIoU of Utonia, but it trails by 1.4--6.0\% with 5\% and 10\%.
With limited annotations, it exceeds Utonia in seven of the eight settings, by 0.3--3.5\%, the largest at 20 points per scene.
\input{tables/data_efficiency}

%% file: tables/data_efficiency.tex
\begin{table}[t]
\centering
\small
\setlength{\tabcolsep}{2pt}
\begin{tabular*}{\exptablewidth}{@{\extracolsep{\fill}}lcccc@{\hskip 8pt}cccc@{}}
\toprule
\multirow{2}{*}[\cmidrulefix]{Encoder} & \multicolumn{4}{c}{Limited scenes} & \multicolumn{4}{c}{Limited annotations} \\
\cmidrule(lr){2-5}\cmidrule(l){6-9}
& 1\% & 5\% & 10\% & 20\% & 20 & 50 & 100 & 200 \\
\midrule
\multicolumn{9}{@{}l}{\textit{Linear probing}} \\
Chorus & 42.0 & 60.3 & 69.6 & 71.3 & 70.1 & 72.3 & 73.3 & 73.7 \\
Utonia & 48.9 & \textbf{68.6} & \textbf{72.9} & \textbf{75.5} & 73.8 & 75.4 & 76.3 & 76.6 \\
\ours (ours) & \textbf{49.0} & 63.4 & 71.2 & 75.1 & \textbf{75.2} & \textbf{76.4} & \textbf{76.9} & \textbf{76.9} \\
\midrule
\multicolumn{9}{@{}l}{\textit{Finetuning}} \\
Chorus & 43.9 & 64.0 & 73.9 & 75.0 & 73.1 & 76.1 & 77.2 & 77.4 \\
Utonia & \textbf{49.4} & \textbf{70.4} & \textbf{76.1} & \textbf{76.8} & 73.0 & 76.2 & 77.9 & \textbf{79.9} \\
\ours (ours) & 49.2 & 64.4 & 74.7 & \textbf{76.8} & \textbf{76.5} & \textbf{77.5} & \textbf{78.2} & 78.8 \\
\bottomrule
\end{tabular*}
\caption{\textbf{Data-efficient semantic segmentation on ScanNet.}
\ours leads seven of the eight limited-annotation settings, while Utonia is stronger with limited scenes.
Validation mIoU (\%) with 1--20\% of the training scenes or 20--200 labeled points per scene.
Baseline results are taken from~\cite{li2026chorus}.}
\label{tab:data_efficiency}
\end{table}

%% file: sec/4_experiments/4_4_scenefun3d_transfer.tex
\subsection{Functionality segmentation}
\label{sec:scenefun3d}

We extend the transfer test from complete objects to functional parts such as handles and buttons, using SceneFun3D~\cite{delitzas2024scenefun3d}.
We finetune each encoder in Volt's segmentation pipeline~\cite{yilmaz2026volt} under a shared training recipe.
On the 30-scene validation split, \ours reaches 57.14 AP$_{50}$, 1.59\% above Chorus (Table~\ref{tab:scenefun3d_transfer}).
This supports reusing the encoder for fine-grained functional parts segmentation.
\input{tables/scenefun3d_transfer}

%% file: tables/scenefun3d_transfer.tex
\begin{table}[t]
\centering
\small
\setlength{\tabcolsep}{2pt}
\begin{tabular*}{\exptablewidthsmall}{@{\extracolsep{\fill}}lcccc@{}}
\toprule
Metric & Volt-B$^\dagger$ & Utonia & Chorus & \ours{} (ours) \\
\midrule
AP$_{50}$ (\%) & 51.28 & 53.06 & 55.55 & \textbf{57.14} \\
\bottomrule
\end{tabular*}
\caption{\textbf{Functionality segmentation on SceneFun3D.}
Our runs use a shared finetuning recipe. \ours scores highest on the 30 validation scenes.
$^\dagger$Volt-B is initialized from a ScanNet200 semantic-segmentation checkpoint.}
\label{tab:scenefun3d_transfer}
\end{table}

%% file: sec/4_experiments/4_6_video3d.tex
\subsection{3D vision-language understanding}
\label{sec:video3d}
We further test encoder feature transfer by adding frozen point features to Video-3D LLM~\cite{zheng2025video3dllm}, following Utonia~\cite{zhang2026utonia}.
The vision-language model (VLM) and adapter are finetuned for visual grounding, dense captioning, and question answering.
All encoders use our shared implementation, with Chorus from its released PC variant.

\ours scores highest on four of the five benchmarks: ScanRefer~\cite{chen2020scanrefer}, Multi3DRefer~\cite{zhang2023multi3drefer}, Scan2Cap~\cite{chen2021scan2cap}, and ScanQA~\cite{azuma2022scanqa} (Table~\ref{tab:video3d}).
Relative to Utonia, the gains include 0.76\% on ScanRefer and 0.67\% on ScanQA.
SQA3D~\cite{ma2023sqa3d} is 0.77\% lower, with Chorus scoring highest.
The frozen encoder features thus benefit a VLM in grounding and captioning, with mixed results in question answering.
\input{tables/video3d}

%% file: tables/video3d.tex
\begin{table}[t]
\centering
\small
\setlength{\tabcolsep}{2pt}
\begin{tabular*}{\exptablewidth}{@{\extracolsep{\fill}}llcccc@{}}
\toprule
\midhead{Benchmark} & \midhead{Metric} & \midhead{None} & \midhead{Utonia} & \midhead{Chorus} & \shortstack{\ours\\(ours)} \\
\midrule
ScanRefer & Acc@0.5 & 52.00 & 52.42 & 52.24 & \textbf{53.18} \\
Multi3DRefer & F1@0.5 & 52.45 & 52.80 & 52.64 & \textbf{52.98} \\
Scan2Cap & CIDEr@0.5 & 80.56 & 82.77 & 82.66 & \textbf{83.36} \\
ScanQA & EM & 29.39 & 29.58 & 29.80 & \textbf{30.25} \\
SQA3D & EM & 59.31 & 59.34 & \textbf{59.65} & 58.57 \\
\bottomrule
\end{tabular*}
\caption{\textbf{Frozen-encoder transfer in Video-3D LLM.}
\ours leads on four of the five benchmarks.
None denotes no added point encoder.
All encoders receive positions and colors, with normals set to zero.
All metrics except CIDEr are percentages.}
\label{tab:video3d}
\end{table}

%% file: sec/4_experiments/4_7_grouped_ablations.tex
\subsection{Ablation studies}
\label{sec:grouped_ablations}
All ablations use the full ScanNet++ training split with fewer epochs than our
main training.
B0 is our adopted configuration: the full two-stream encoder
trained on GS and PC with language, visual, and instance objectives.
B2 uses instance-only training.
We report foreground language mIoU and instance AP$_{50}$ (\%) from automatic segmentation.

\boldparagraph{How does GS+PC training compare with GS-only?}
We keep the two-stream encoder fixed and compare GS+PC training (B0)
with GS-only training (E1), evaluating both models on GS and PC
(Table~\ref{tab:ablation_encoder}).
GS+PC training improves language mIoU by 0.9/0.5\% on GS/PC, so native
PC training also benefits GS language encoding.
Instance AP$_{50}$ is similar on PC (+0.3\%), but GS+PC training lowers
GS AP$_{50}$ by 2.2\% relative to GS-only training.

\boldparagraph{Does the GS-specific stream add value?}
We then keep joint GS+PC training fixed and remove the GS-specific stream
and its fusion modules (E2).
GS positions, colors, and normals still pass through the common encoder.
The stream adds 0.7/1.0\% to GS/PC language mIoU,
while instance AP$_{50}$ is nearly unchanged (+0.1/+0.2\%).
PC language also improves, although PC inputs use only the common encoder.
Initializing the common encoder from scratch (E3) lowers all four scores.

\begin{table}[t]
\centering
\small
\setlength{\tabcolsep}{2pt}
\begin{tabular*}{\exptablewidth}{@{\extracolsep{\fill}}llcccc@{}}
\toprule
\multirow{2}{*}{Run} & \multirow{2}{*}{Variant} & \multicolumn{2}{c}{Language} & \multicolumn{2}{c}{AP$_{50}$} \\
& & GS & PC & GS & PC \\
\midrule
B0 & Full configuration & \textbf{33.5} & \textbf{32.1} & 49.8 & \textbf{52.0} \\
E1 & GS-only training    & 32.6 & 31.6 & \textbf{52.0} & 51.7 \\
E2 & Common encoder only & 32.8 & 31.1 & 49.7 & 51.8 \\
E3 & Init. from scratch  & 27.4 & 26.6 & 46.1 & 47.7 \\
\bottomrule
\end{tabular*}
\caption{\textbf{Training inputs and encoder design.}
Independent changes to B0, with training objectives fixed.
E1 retains both encoder streams, and E2 retains GS+PC training.}
\label{tab:ablation_encoder}
\end{table}

\begin{table}[t]
\centering
\small
\setlength{\tabcolsep}{2pt}
\begin{tabular*}{\exptablewidth}{@{\extracolsep{\fill}}llcccc@{}}
\toprule
\multirow{2}{*}{Run} & \multirow{2}{*}{Objectives} & \multicolumn{2}{c}{Language} & \multicolumn{2}{c}{AP$_{50}$} \\
& & GS & PC & GS & PC \\
\midrule
B0 & L + V + I & \textbf{33.5} & 32.1 & \textbf{49.8} & 52.0 \\
B1 & L + V     & \textbf{33.5} & \textbf{33.2} & --- & --- \\
B2 & I         & --- & --- & 49.7 & \textbf{52.3} \\
\bottomrule
\end{tabular*}
\caption{\textbf{Training objectives.}
All runs use GS+PC training. L: language; V: visual; I: instance.}
\label{tab:ablation_objectives}
\end{table}

\boldparagraph{Can one encoder support both tasks?}
We compare training all three objectives together (B0) with language+visual (B1)
and instance-only (B2) training (Table~\ref{tab:ablation_objectives}).
B0 matches B1's GS language mIoU, with a 1.1\% decrease on PC.
Its instance AP$_{50}$ stays within 0.3\% of B2 on both inputs.
A shared encoder can therefore support both tasks while largely retaining
their individual performance.

\begin{table}[t]
\centering
\small
\setlength{\tabcolsep}{2pt}
\begin{tabular*}{\exptablewidth}{@{\extracolsep{\fill}}lllcc@{}}
\toprule
\multirow{2}{*}{Run} & \multirow{2}{*}{Quality prediction} & \multirow{2}{*}{Mask decoder} & \multicolumn{2}{c}{AP$_{50}$} \\
& & & GS & PC \\
\midrule
B2 & Hybrid & Full & \textbf{49.7} & \textbf{52.3} \\
H1 & Pooled context & Full             & 47.0 & 48.6 \\
H2 & None           & Full             & 46.0 & 45.9 \\
H4 & None           & Fine dot-product & 45.3 & 46.7 \\
\bottomrule
\end{tabular*}
\caption{\textbf{Instance-head design.}
All variants use instance-only training.
``Full'' denotes our adopted mask decoder.}
\label{tab:ablation_instance_head}
\end{table}

\boldparagraph{Which instance-head choices matter?}
Using B2 as the reference, we examine quality prediction and mask decoding
(Table~\ref{tab:ablation_instance_head}).
Hybrid quality combines learned context with mask and geometry statistics,
and gives the best AP$_{50}$ on both inputs.
With the decoder fixed, it improves GS/PC AP$_{50}$ by 2.7/3.7\% over
pooled-context quality (H1) and by 3.7/6.4\% over no quality prediction (H2).
Without it, the fine dot-product decoder (H4) is on par with the full one.

\begin{table}[t]
\centering
\small
\setlength{\tabcolsep}{2pt}
\begin{tabular*}{\exptablewidth}{@{\extracolsep{\fill}}llcccc@{}}
\toprule
\multirow{2}{*}{Run} & \multirow{2}{*}{Added PC data} & \multicolumn{2}{c}{Language} & \multicolumn{2}{c}{AP$_{50}$} \\
& & GS & PC & GS & PC \\
\midrule
B0 & None & \textbf{33.5} & \textbf{32.1} & 49.8 & 52.0 \\
D1 & Hypersim            & 32.9 & 32.0 & 51.1 & 52.7 \\
D2 & Hypersim + UrbanSyn & 33.0 & 31.6 & \textbf{51.6} & \textbf{53.3} \\
\bottomrule
\end{tabular*}
\caption{\textbf{Additional PC supervision.}
We add indoor Hypersim, then outdoor UrbanSyn, using only PC instance labels.}
\label{tab:ablation_data}
\end{table}

\boldparagraph{Can PC-only data improve GS inference?}
We add PC instance supervision in two steps (Table~\ref{tab:ablation_data}):
indoor Hypersim (D1), then outdoor UrbanSyn as well (D2).
Hypersim improves instance AP$_{50}$ on both inputs.
UrbanSyn brings a further 0.5/0.6\% gain in GS/PC AP$_{50}$ on indoor ScanNet++,
taking the total gains over B0 to 1.8/1.3\%.
Even outdoor PC supervision therefore helps indoor GS instance segmentation,
without adding GS training data.
With both sources, language mIoU is 0.5\% below B0 on both inputs.
Since the added sources provide only PC instance supervision, this trade-off
suggests that the training mixture should balance supervision across representations
and tasks.

%% file: sec/4_experiments/4_8_rotation_robustness.tex
\boldparagraph{Rotation robustness.}
We test language predictions and encoder features on GS inputs under uniformly sampled $\mathrm{SO}(3)$ rotations.
The foreground mIoU of \ours is nearly unchanged under rotation, with a 0.39\% decrease on ScanNet++ and a 0.53\% increase on InteriorGS, whereas Chorus drops to 4.60 and 3.21 (Table~\ref{tab:rotation_ablation}).
\input{tables/rotation_ablation}

Analogous to image retrieval in DINOv3~\cite{simeoni2025dinov3},
we test whether encoder features preserve instance identity across random rotations:
upright ground-truth instance descriptors retrieve their rotated counterparts
within each scene using cosine similarity.
\ours common encoder leads Chorus and Utonia across all three
datasets, reaching 97.16\% R@1 on ScanNet200
(Table~\ref{tab:rotation_retrieval}).
Figure~\ref{fig:rotation_pca} visualizes feature consistency
across rotations using PCA.

\input{tables/rotation_retrieval}
\input{figures/fig_rotation_pca}

%% file: tables/rotation_ablation.tex
\begin{table}[t]
\centering
\small
\setlength{\tabcolsep}{2pt}
\begin{tabular*}{\exptablewidthsmall}{@{\extracolsep{\fill}}lcccc@{}}
\toprule
\multirow{2}{*}{Model} & \multicolumn{2}{c}{ScanNet++} & \multicolumn{2}{c}{InteriorGS} \\
& Upright & Rotated & Upright & Rotated \\
\midrule
Chorus & 29.60 & 4.60 & 15.70 & 3.21 \\
\ours{} (ours) & \textbf{35.60} & \textbf{35.21} & \textbf{24.90} & \textbf{25.43} \\
\bottomrule
\end{tabular*}
\caption{\textbf{Semantic segmentation under random 3D rotations.}
Foreground mIoU (\%). Under rotation, \ours changes by $-$0.39\% on ScanNet++ and $+$0.53\% on InteriorGS.}
\label{tab:rotation_ablation}
\end{table}

%% file: tables/rotation_retrieval.tex
\begin{table}[t]
\centering
\small
\setlength{\tabcolsep}{2pt}
\begin{tabular*}{\exptablewidth}{@{\extracolsep{\fill}}lccc@{}}
\toprule
Dataset / split & Chorus & Utonia & \ours{} (ours) \\
\midrule
ScanNet200 val & 52.39\,/\,74.02 & 65.32\,/\,85.99 & \textbf{97.16\,/\,99.77} \\
ScanNet++ val & 40.10\,/\,61.48 & 39.20\,/\,60.39 & \textbf{89.76\,/\,98.09} \\
InteriorGS test & 23.39\,/\,39.62 & 19.14\,/\,34.50 & \textbf{55.67\,/\,73.79} \\
\bottomrule
\end{tabular*}
\caption{\textbf{Instance retrieval across random 3D rotations.}
Scene-averaged R@1\,/\,R@3 (\%) on GS inputs, using 312 ScanNet200, 50 ScanNet++, and 100 InteriorGS scenes.
\ours common encoder scores highest across all three datasets.}
\label{tab:rotation_retrieval}
\end{table}

%% file: figures/fig_rotation_pca.tex
\begin{figure}[t]
\centering
\includegraphics[width=\columnwidth]{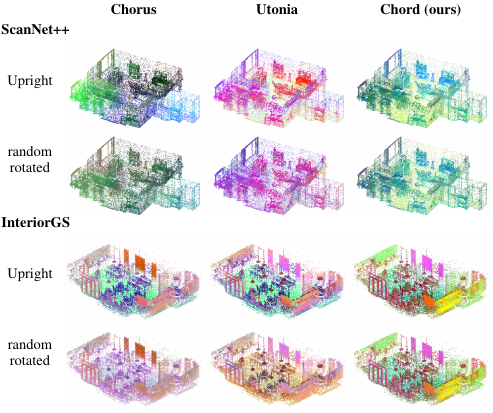}
\caption{\textbf{Encoder features under random 3D rotations.}
\ours better preserves feature patterns after rotation in these two examples: ScanNet++ (top) and InteriorGS (bottom).
Each upright/rotated pair shares a PCA basis and color scale, so corresponding locations should ideally keep the same color.
Colors are not comparable across encoders.
\mbox{\textit{Best viewed in color.}}}
\label{fig:rotation_pca}
\end{figure}

%% file: sec/4_experiments/4_8_agentic_instance.tex
\boldparagraph{Agentic instance segmentation.}
We ask GPT-6 Astra and Claude Fable 5.2, both using \emph{extra high} reasoning,
to segment complete objects in 50 ScanNet++~\cite{yeshwanth2023scannetpp}
validation point clouds.
The agents write Python scripts using basic packages, without ready-made
segmentation pipelines or pretrained perception models.
They refine masks by inspecting rendered views.
Automatic segmentation with our instance head reaches 59.51 F1 at IoU $>0.50$, compared with
29.74 for Fable, the higher-scoring agent (Table~\ref{tab:agentic_instance}).
The 29.77\% gap highlights the difficulty of recovering complete 3D objects
from point clouds through code-based tool use and visual review alone.
\input{tables/agentic_instance}

%% file: tables/agentic_instance.tex
\begin{table}[t]
\centering
\small
\setlength{\tabcolsep}{2pt}
\begin{tabular*}{\exptablewidth}{@{\extracolsep{\fill}}llcccc@{}}
\toprule
\midhead{Model} & \midhead{Harness} & \midhead{Prec.} & \midhead{Rec.} & \midhead{F1} & \shortstack{Time\\(min)} \\
\midrule
GPT-6 Astra & Codex & 18.94 & 27.69 & 22.49 & 69.0 \\
Fable 5.2 & Claude Code & 21.75 & 47.02 & 29.74 & 75.6 \\
\ours{} (ours) & --- & \textbf{65.43} & \textbf{54.57} & \textbf{59.51} & 4.3 \\
\bottomrule
\end{tabular*}
\caption{\textbf{Agentic instance segmentation on ScanNet++.}
Precision/recall/F1 (\%) at IoU $>0.50$ on 50 validation scenes. Time is the total over the 50 scenes. \ours leads by nearly 30\% F1.}
\label{tab:agentic_instance}
\end{table}

%% file: sec/5_discussion.tex
\section{Limitations}
\label{sec:discussion}

Precomputing lifted features makes image supervision straightforward to use, but preparing and storing them becomes costly as the training data grows. Combining existing datasets also preserves differences in what they label as one instance. Our source-conditioned heads help accommodate these conventions, but the current pretraining lacks consistent labels for both objects and their parts. A shared data engine could establish a common labeling policy across sources and extend the current object-level supervision to parts. The current study also covers only two point-based formats, point clouds and Gaussian splats; extending the encoder to other 3D formats remains open.

%% file: sec/6_conclusion.tex
\section{Conclusion}
\label{sec:conclusion}

We introduce \ours, a small step toward a versatile 3D encoder. It learns jointly from Gaussian splats and point clouds using knowledge from image foundation models and 3D instance annotations. 
The shared heads segment instances and open-vocabulary classes, and the encoder’s features transfer to segmentation and vision-language tasks.
We envision a general-purpose 3D encoder pretrained across 3D formats, across scene types and scales, and importantly, jointly across 3D and other data modalities.

%% file: supp/A_method_details.tex
\section{Method details}
\label{sec:supp-method}
This section completes \arxivlink{sec:method}{the Method} of the main paper.
It gives the model configuration, the settings of the instance head, the source conditioning, the GS-to-PC transfer settings, and the selector head used for GS inference.

\subsection{Model configuration}
\label{sec:supp-model}
\input{tables/supp_model_config}
Table~\ref{tab:supp_model_config} lists the configuration of the two encoder streams.
The common encoder takes position, color, and normal as nine input channels, and the GS-specific stream takes opacity, a rotation quaternion, and scale as eight channels.
The GS-specific stream is one third narrower at every stage.

In the readout of \mainEqFusion, the scale $\alpha_l$ starts at 0.1.
Concatenating the five stage readouts gives a 1,386-dim dense descriptor.
The language and visual heads are MLPs whose outputs match the 1,152-dim SigLIP~2 and 1,024-dim DINOv3 features.
The instance head maps the descriptor to 64-dim mask features.
Its coarse context comes from the readouts of the two deepest stages and passes through two two-way attention blocks.
The weight $\eta$ of the coarse term in \mainEqMask starts at zero.
The encoder has 201M parameters, and the instance head adds 2.80M.
At inference, we encode a scene once, and all prompts share its mask features and context.

\subsection{Promptable instance head}
\label{sec:supp-instance}
\boldparagraph{Prompts.}
We draw six prompts for every instance with at least 20 samples, up to 512 prompts per view.
A prompt is a foreground point, a foreground point with one to three background points, or a bounding box.
The three types are drawn with probabilities 0.76, 0.12, and 0.12.

\boldparagraph{Losses.}
The binary cross-entropy, Dice, and focal losses have weights 1, 1, and 4.
The quality head regresses the IoU between the mask thresholded at 0.5 and its target, using a smooth-$L_1$ loss with weight 0.5.
The instance-consistency loss has a weight that rises from 0.1 to 1.0 early in training and then decays with a cosine schedule.

\boldparagraph{Partial labels.}
Unlabeled samples never provide prompts.
Whether they count as background depends on how a source is labeled.
Where the annotation covers the whole scene, unlabeled samples are negatives for every prompt.
Labels derived from 3D boxes, and GS labels transferred from the paired PC, leave some object samples unlabeled (Sec.~\ref{sec:supp-data-prep}).
For these inputs, which are all GS inputs and the ARKitScenes PCs, the mask loss excludes unlabeled samples.

\boldparagraph{Automatic segmentation.}
We place seeds uniformly in space on a 5\,cm grid and decode each seed as a single point prompt.
The masks are ranked by predicted quality, and overlapping ones are suppressed, first by box IoU and then by mask IoU.
In indoor scenes, we then restrict each kept mask to the connected component that contains its seed.

\subsection{Source conditioning}
\label{sec:supp-conditioning}
In the instance decoder, an MLP of hidden width 128 predicts the residual affine coefficients from a 64-dim source embedding.
The language and visual heads each learn one output adapter per source.
All coefficients start at zero, so training begins from the unconditioned model.
During training, we drop the source identity of each scene chunk with probability 0.5.
The language and visual heads share this draw, and the instance decoder draws independently.
A dropped identity sets the coefficients to zero, as at inference.

\subsection{GS-to-PC transfer}
\label{sec:supp-transfer}
The transfer losses of \mainEqTransfer compare group means between a PC and its paired GS observation.
Language groups are semantic classes, and visual groups are instances.
The stored-target mean of a group averages the targets of its Gaussians that carry one.

A group enters the fixed term when its GS side has at least one stored target and its PC side has at least 20 samples.
It enters the predicted term when both sides have at least 20 samples, so this term also reaches groups without stored targets.
For each term, we use up to 64 randomly chosen groups per scene and up to 256 samples per group on each side.
We average the loss over the groups of a scene and then over scenes, so that scenes with many groups do not dominate.
The fixed and predicted terms have weights 0.25 and 0.10.
We pair views of the same strength, weak GS with weak PC and strong GS with strong PC.

\input{supp/A_method_details/A_5_selector}

%% file: tables/supp_model_config.tex
\begin{table}[b]
\centering
\small
\setlength{\tabcolsep}{2pt}
\begin{tabular*}{\exptablewidth}{@{\extracolsep{\fill}}lcc@{}}
\toprule
Setting & Common encoder & GS-specific stream \\
\midrule
Input channels & 9 & 8 \\
Stage depths & 3, 3, 3, 12, 3 & 3, 3, 3, 12, 3 \\
Stage widths & 54, 108, 216, 432, 576 & 36, 72, 144, 288, 384 \\
Attention heads & 3, 6, 12, 24, 32 & 3, 6, 12, 24, 32 \\
\bottomrule
\end{tabular*}
\caption{\textbf{Encoder configuration.}
Both streams have five stages, and the GS-specific stream is narrower.}
\label{tab:supp_model_config}
\end{table}

%% file: supp/A_method_details/A_5_selector.tex
\subsection{Selector head for GS inference}
\label{sec:supp-selector}
The feature lifting is sparse (Sec.~\ref{sec:supp-data-prep}), so only part of the Gaussians of a scene carry a stored target, and the language and visual heads are trained only there.
A selector head predicts these Gaussians, so that the two heads can be evaluated there at inference.
It is an MLP with one hidden layer on the dense descriptor, and it outputs the probability that a Gaussian carries a target.
Its supervision is the index of the lifted Gaussians: we use binary cross-entropy on the Gaussians with and without a target, together with a smooth-$L_1$ term that matches the mean predicted probability to the true fraction of targets.
Its loss weight starts at 1.0 and decays with a cosine schedule.

At inference on GS inputs, we evaluate the language and visual heads on the Gaussians whose probability exceeds 0.5, and every other location takes the prediction of its nearest selected Gaussian.
The instance head uses all Gaussians, and PC inputs are always evaluated densely.

\input{tables/supp_selector}
Table~\ref{tab:supp_selector} compares inference with the selector head against dense inference, which evaluates the two heads on every Gaussian.
The selector head is effective: predicting on about half of the Gaussians is on par with predicting on all of them.
It selects 45\% to 60\% of the Gaussians, and its foreground mIoU stays within 0.3\% of dense inference on all three benchmarks.
It also lowers the peak GPU memory of the evaluation by 20\% to 32\%.

%% file: tables/supp_selector.tex
\begin{table}[t]
\centering
\small
\setlength{\tabcolsep}{2pt}
\begin{tabular*}{\exptablewidth}{@{\extracolsep{\fill}}lccc@{}}
\toprule
Inference & ScanNet200 & ScanNet++ & InteriorGS \\
\midrule
Dense & 25.44 & \textbf{34.51} & \textbf{24.25} \\
Selector head (ours) & \textbf{25.46} & 34.27 & 24.11 \\
\midrule
Selected Gaussians (\%) & 45.1 & 59.7 & 49.1 \\
\bottomrule
\end{tabular*}
\caption{\textbf{Selector and dense inference on GS inputs.}
The selector head selects about half of the Gaussians at nearly the same accuracy.
Foreground mIoU (\%) of the language head without mask refinement, with both settings evaluated in the same setup.}
\label{tab:supp_selector}
\end{table}

%% file: supp/B_training.tex
\section{Training}
\label{sec:supp-training}
This section describes the training data, how we prepare it, and the training settings.

\input{supp/B_training/B_1_training_data}
\input{supp/B_training/B_2_data_preparation}
\input{supp/B_training/B_3_training_schedule}

%% file: supp/B_training/B_1_training_data.tex
\subsection{Training data}
\label{sec:supp_training_data}
\input{figures/fig_training_sources}
\input{tables/training_data_stats}Our joint training mixture combines 17 sources spanning object, indoor, street, urban, and forest scenes.
Figure~\ref{fig:training_sources} shows examples from twelve of them, and Table~\ref{tab:training_data_stats} summarizes all sources.
Five sources provide paired GS and PC observations of the same scenes, three provide GS only, and nine provide PCs only.
Paris-Lille-3D, WHU-Urban3D, and FOR-instanceV2 come without color.
The table counts each paired scene once and counts instance annotations separately for GS and PC.
All counts precede the cropping and sampling applied during training.

The last column of the table lists the heads that each source supervises.
Lifted SigLIP~2~\cite{tschannen2025siglip2} and DINOv3~\cite{simeoni2025dinov3} features train the language~\langbadge{} and visual~\dinobadge{} heads, and instance annotations train the instance head~\instbadge{}.
On the paired sources, the GS-to-PC transfer also supervises the language and visual predictions of the PC.
Matterport3D and DL3DV provide feature targets only, and the nine PC-only sources provide instance annotations only.

%% file: figures/fig_training_sources.tex
\begin{figure*}[t]
\centering
\includegraphics[width=\textwidth]{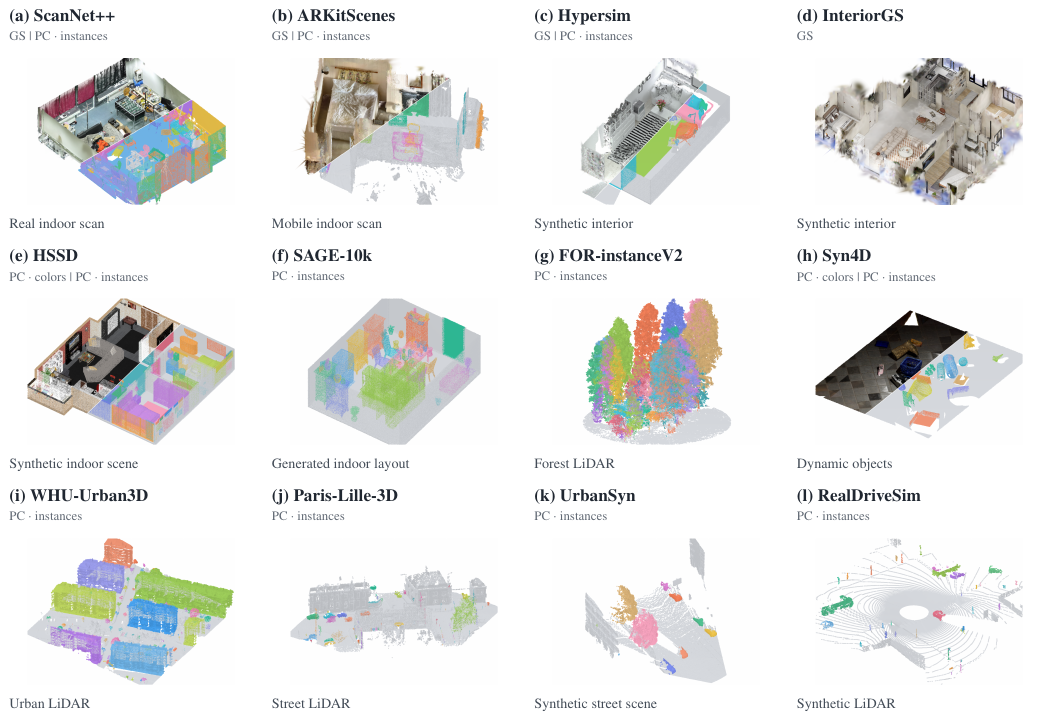}
\caption{\textbf{Heterogeneous sources in one joint training mixture.}
Examples from twelve of the 17 training sources.
Panels split by a diagonal show appearance (upper left) and PC instance annotations
(lower right): appearance comes from GS renderings for paired sources and
from PC colors for HSSD and Syn4D.
Colors distinguish annotated instances, and gray marks unlabeled points.}
\label{fig:training_sources}
\end{figure*}

%% file: tables/training_data_stats.tex
\begin{table*}[t]
\centering
\begingroup
\small
\setlength{\tabcolsep}{5pt}
\renewcommand{\arraystretch}{1.22}
\newcommand{\allheads}{\langbadge\hspace{2pt}\dinobadge\hspace{2pt}\instbadge}
\newcommand{\featureheads}{\langbadge\hspace{2pt}\dinobadge\hspace{2pt}\phantom{\instbadge}}
\newcommand{\instancehead}{\phantom{\langbadge}\hspace{2pt}\phantom{\dinobadge}\hspace{2pt}\instbadge}
\begin{tabular*}{\textwidth}{@{\extracolsep{\fill}}lcrrrc@{}}
\toprule
\multirow{2}{*}[\cmidrulefix]{Source} & \multirow{2}{*}[\cmidrulefix]{Input} & \multirow{2}{*}[\cmidrulefix]{Scenes} & \multicolumn{2}{c}{Instance annotations} & \multirow{2}{*}[\cmidrulefix]{Supervised heads} \\
\cmidrule(lr){4-5}
& & & GS & PC & \\
\midrule
ARKitScenes~\cite{baruch2021arkitscenes} & GS+PC & 1,290 & 27,434 & 27,436 & \allheads \\
ScanNet~\cite{dai2017scannet} & GS+PC & 1,301 & 48,217 & 38,349 & \allheads \\
ScanNet++~\cite{yeshwanth2023scannetpp} & GS+PC & 906 & 65,578 & 65,578 & \allheads \\
HM3D~\cite{ramakrishnan2021hm3d} & GS+PC & 900 & 114,241 & 114,339 & \allheads \\
Hypersim~\cite{roberts2021hypersim} & GS+PC & 412 & 57,235 & 57,949 & \allheads \\
\midrule
InteriorGS~\cite{miao2026towards} & GS & 900 & 238,755 & --- & \allheads \\
Matterport3D~\cite{chang2017matterport3d} & GS & 1,788\rlap{\textsuperscript{a}} & 0 & --- & \featureheads \\
DL3DV~\cite{ling2024dl3dv} & GS & 4,761\rlap{\textsuperscript{b}} & 0 & --- & \featureheads \\
\midrule
HSSD~\cite{khanna2024hssd} & PC & 168 & --- & 53,846 & \instancehead \\
Replica~\cite{straub2019replica} & PC & 18 & --- & 2,443 & \instancehead \\
SAGE-10k~\cite{xia2026sage} & PC & 10,000 & --- & 861,663 & \instancehead \\
WHU-Urban3D~\cite{han2024whuurban3d} & PC & 50 & --- & 7,687 & \instancehead \\
Paris-Lille-3D~\cite{roynard2018parislille3d} & PC & 4 & --- & 1,695 & \instancehead \\
FOR-instanceV2~\cite{xiang2025forestformer3d} & PC & 65 & --- & 9,390 & \instancehead \\
UrbanSyn~\cite{gomez2025urbansyn} & PC & 7,519 & --- & 90,738 & \instancehead \\
RealDriveSim~\cite{jadon2025realdrivesim} & PC & 12,686\rlap{\textsuperscript{c}} & --- & 823,227 & \instancehead \\
Syn4D~\cite{jiang2026syn4d} & PC & 256\rlap{\textsuperscript{d}} & --- & 5,318\rlap{\textsuperscript{d}} & \instancehead \\
\midrule
\textbf{Total (17 sources)} & & \textbf{43,024} & \textbf{551,460} & \textbf{2,159,658} & \\
\bottomrule
\end{tabular*}
\endgroup
\caption{\textbf{Training-source composition.}
GS and PC denote Gaussian splats and point clouds.
Scene counts follow each source's prepared units, with exceptions noted below.
Instance counts sum the distinct instances of each scene and format, without deduplication between GS and PC.
A dash marks a format that the source lacks, and zero a format without instance annotations.}
\label{tab:training_data_stats}
\vspace{4pt}
\begin{minipage}{\textwidth}
\footnotesize
\textsuperscript{a}\,Matterport3D counts original regions in the training and validation splits.\\
\textsuperscript{b}\,DL3DV uses only the filtered outdoor scenes. Indoor scenes are excluded.\\
\textsuperscript{c}\,RealDriveSim reports LiDAR scans only. Front-view point clouds used in training are excluded from this table.\\
\textsuperscript{d}\,Syn4D counts 256 sequences (6,400 timestamp clouds). Instance
IDs are counted once per sequence by taking their union across timestamps.
\end{minipage}
\end{table*}

%% file: supp/B_training/B_2_data_preparation.tex
\subsection{Data preparation}
\label{sec:supp-data-prep}
All sources are converted to one format before training.
A GS scene stores the center, color, opacity, scale, and rotation of each Gaussian, together with an estimated normal.
A PC stores positions and normals, with colors where available.
Every sample has an instance ID, which is $-1$ if unlabeled.

\boldparagraph{Gaussian splats.}
GS scenes are optimized per scene from posed images.
Optimized scenes can contain floaters and oversized Gaussians.
For DL3DV, we keep the outdoor scenes and remove Gaussians whose scale lies far above the typical scale of their scene, as well as isolated Gaussians with almost no neighbors.
For ARKitScenes, HM3D, and Hypersim, we remove Gaussians that lie far from the paired PC, for example beyond 15\,cm on HM3D.
InteriorGS scenes are cropped to the extent of their collision meshes.

\boldparagraph{Feature lifting.}
We compute SigLIP~2 and DINOv3 feature maps for the training images and lift them to the Gaussians offline.
Our lifting adapts VALA~\cite{wang2025vala}.
In each view, a Gaussian takes the feature at its projected center only if it contributes visibly to the rendering, and its features from different views are aggregated with weights given by these contributions.
The lifting is therefore sparse, and Gaussians that contribute little in every view receive no feature.
In most sources, 25\% to 60\% of the Gaussians carry a feature, and their indices supervise the selector head of Sec.~\ref{sec:supp-selector}.

\boldparagraph{Point clouds.}
ScanNet, ScanNet++, HM3D, and Replica use the points of their annotated meshes, and ARKitScenes uses its laser scans.
HSSD and SAGE-10k are sampled on the mesh surface and voxelized at 2\,cm.
Hypersim, UrbanSyn, and Syn4D provide rendered RGB-D frames, which we back-project.
Hypersim is fused into one cloud per scene and voxelized at 2\,cm.
Syn4D is fused into one cloud per timestamp from its four cameras and voxelized at 1\,cm.
UrbanSyn yields one cloud per view from depth up to 50\,m.
The LiDAR sources WHU-Urban3D, Paris-Lille-3D, and FOR-instanceV2 are voxelized at 5\,cm.
RealDriveSim contributes the first and last LiDAR scan of each sequence, cropped to a 100\,m square around the sensor, together with point clouds back-projected from its front camera.
We estimate missing normals.

\boldparagraph{Instance labels.}
PC labels follow the annotation of each source.
ScanNet, ScanNet++, HM3D, and Replica provide annotated meshes.
HM3D annotates 181 of its 900 scenes, and the others contribute image features only.
HSSD and SAGE-10k provide object placements.
In SAGE-10k, every placed object, door, and window is one instance, and walls, floors, and ceilings stay unlabeled.
In HSSD, a composite asset, such as a dining table with its chairs, is split into its member objects where the release provides a reliable decomposition.
Hypersim, Syn4D, UrbanSyn, and RealDriveSim provide rendered or simulated object identities, and in Syn4D an object keeps its ID over the 25 timestamps of a sequence.
ARKitScenes has no point-level labels, so each point inside an oriented 3D box from EmbodiedScan~\cite{wang2024embodiedscan} takes the ID of that box.

The three LiDAR sources provide point labels.
In the outdoor sources, we keep IDs for countable objects such as vehicles, pedestrians, poles, and trees, and leave surfaces such as road and terrain unlabeled.
This keeps six classes in Paris-Lille-3D and 33 in RealDriveSim, and buildings keep their IDs only in WHU-Urban3D.
A tree in FOR-instanceV2 is one instance that includes its trunk, branches, and leaves.
UrbanSyn labels traffic participants only.
We add tree instances from its vegetation class, keeping a candidate only when it has exactly one trunk.

GS scenes carry no instance annotation of their own.
For ScanNet++, HM3D, and Hypersim, each Gaussian takes the label of its nearest PC point, and Gaussians without a labeled point nearby stay unlabeled.
For ARKitScenes and ScanNet, a Gaussian whose center lies inside an box~\cite{wang2024embodiedscan} takes the ID of that box.
The ScanNet PCs keep their mesh labels, which is why the GS and PC instance counts of ScanNet differ in Table~\ref{tab:training_data_stats}.
InteriorGS is labeled in the same way with its bounding box annotations.

\boldparagraph{Outlier handling.}
Instance labels can be wrong in ways that hurt a mask objective, most often when one ID covers several separate objects.
We audit the indoor sources for instances that split into several large, disconnected parts.
After voxelization at 0.5\,m, an instance is flagged when a second connected part holds at least 10\% of its points.
We review the flagged instances and mark the faulty ones as unlabeled.
A similar check on WHU-Urban3D, with size limits per class, found reused IDs throughout many of its airborne scans, so we drop these scans and unlabel the few affected instances in the mobile scans.
In HSSD, composite assets without a reliable decomposition stay unlabeled.
In UrbanSyn, instances with fewer than 85 pixels are unlabeled, depth outliers are removed from the masks, and the 20 views without any instance are omitted.
For Hypersim, we skip frames with malformed camera poses and exclude the scene whose fused geometry is broken.

%% file: supp/B_training/B_3_training_schedule.tex
\subsection{Training settings}
\label{sec:supp-schedule}
\input{tables/supp_training_settings}
\boldparagraph{Views.}
We split large scenes into overlapping chunks, a few meters wide indoors and tens of meters wide outdoors.
Each chunk is encoded as a weak and a strong view in every representation it provides.
Weak views rotate by any angle about the vertical axis and by at most 2.8$^\circ$ about each horizontal axis.
Strong views rotate by any angle about all three axes.
The rotation about each axis is applied with probability 0.5.
Both view types also flip the scene at random and scale it by a factor between 0.9 and 1.1.
Paired GS and PC views of the same strength share the sampled transform.
We voxelize inputs at 2\,cm.
Outdoor sources are first scaled by 0.2 and forest scenes by 0.1, so their voxels measure 10\,cm and 20\,cm at the original scale.

\boldparagraph{Stages.}
We train in two stages, as in \arxivlink{sec:experiments}{the main paper}.
In the first stage, we initialize the common encoder from Utonia~\cite{zhang2026utonia} and train the encoder and the instance head on the sources with instance annotations.
In the second stage, we start from this model, add the language, visual, and selector heads, and train all objectives on the 17 sources.

\boldparagraph{Sampling.}
The sources differ greatly in size, so in each data epoch of the joint stage we draw a set number of chunks from every source, and no source dominates.
A data epoch takes 3,000 chunks from each source with GS input except ARKitScenes and about 2,000 from every other source, about 41,000 chunks in total.
Smaller sources are revisited within a data epoch, and larger ones are subsampled.
To raise GPU utilization and speed up training, we pack two chunks into one batch element for most PC-only sources, which supervise only the instance head.

\boldparagraph{Schedule.}
One training epoch spans six data epochs.
We scale the newly added objectives by a factor that rises linearly from 0.1 to 1 over the first 10 training epochs.
The predicted term of the GS-to-PC transfer is then scaled from 0 to 1 over the next 10.
The language contrastive loss has weight 0.02 and joins after 25 training epochs.
Table~\ref{tab:supp_training_settings} lists the optimization settings of the joint training stage.

%% file: tables/supp_training_settings.tex
\begin{table}[t]
\centering
\small
\setlength{\tabcolsep}{2pt}
\begin{tabular*}{\exptablewidth}{@{\extracolsep{\fill}}ll@{}}
\toprule
Setting & Value \\
\midrule
Optimizer & AdamW, weight decay 0.05 \\
Peak learning rate, encoder & $1\times10^{-4}$ \\
Peak learning rate, instance head & $3\times10^{-4}$ \\
Peak learning rate, two-way blocks & $1\times10^{-4}$ \\
Peak learning rate, other heads & $1\times10^{-3}$ \\
Learning-rate schedule & Cosine with 5\% warm-up \\
Batch size & 48 \\
Gradient clipping & 1.0 \\
Drop path & 0.3 \\
Precision & bfloat16 mixed precision \\
Voxel size & 2\,cm \\
Samples per view & Up to 192k \\
\bottomrule
\end{tabular*}
\caption{\textbf{Settings of the joint training stage.}
The other heads are the language, visual, and selector heads.}
\label{tab:supp_training_settings}
\end{table}

%% file: supp/C_evaluation_details.tex
\section{Evaluation details}
\label{sec:supp-evaluation}
\input{tables/supp_models}
This section gives the protocol of each experiment, in the order of \arxivlink{sec:experiments}{the main paper}.
Table~\ref{tab:supp_models} lists the \ours model behind each experiment.
The full model is trained on all 17 sources.
Two smaller models use the same architecture and objectives on fewer sources: a three-source model, whose training data match those of Chorus~\cite{li2026chorus}, and a ScanNet model.
The ablation runs train on ScanNet++.

\input{supp/C_evaluation_details/C_1_promptable_instance}
\input{supp/C_evaluation_details/C_2_forest_instance}
\input{supp/C_evaluation_details/C_3_open_vocab_semseg}
\input{supp/C_evaluation_details/C_4_encoder_transfer}
\input{supp/C_evaluation_details/C_5_data_efficiency}
\input{supp/C_evaluation_details/C_6_scenefun3d_transfer}
\input{supp/C_evaluation_details/C_7_video3d}
\input{supp/C_evaluation_details/C_8_ablation_studies}
\input{supp/C_evaluation_details/C_9_rotation_robustness}
\input{supp/C_evaluation_details/C_10_agentic_instance}

%% file: tables/supp_models.tex
\begin{table}[t]
\centering
\small
\setlength{\tabcolsep}{2pt}
\begin{tabular*}{\exptablewidth}{@{\extracolsep{\fill}}lp{0.66\columnwidth}@{}}
\toprule
Training data & Experiments \\
\midrule
17 sources & Promptable and tree segmentation, open-vocabulary segmentation, SPFormer on ScanNet++, functionality segmentation, rotation robustness, agentic segmentation \\
\addlinespace[2pt]
Three sources & Open-vocabulary segmentation (three-source row), 3D vision-language understanding \\
\addlinespace[2pt]
ScanNet & SPFormer and PointGroup on ScanNet and ScanNet200, data efficiency on ScanNet \\
\addlinespace[2pt]
ScanNet++ & Ablation studies \\
\bottomrule
\end{tabular*}
\caption{\textbf{\ours models used in the experiments.}
The three sources are ScanNet, ScanNet++, and Matterport3D.}
\label{tab:supp_models}
\end{table}

%% file: supp/C_evaluation_details/C_1_promptable_instance.tex
\subsection{Promptable 3D instance segmentation}
\label{sec:supp-promptable-instance}
\input{figures/fig_promptable_comparison}
All methods receive point clouds with color where available, without images or class names.
\ours uses no input normals in this experiment.

\boldparagraph{Clicks and scoring.}
Each annotated target with at least ten points receives one click, placed at the target point nearest to its centroid and shared by all methods.
Each method keeps its own input normalization and sampling.
Point-SAM runs its KNN variant and selects among its candidate masks by predicted IoU.
We restore predictions to the original points, threshold them at 0.5, and average IoU over targets, counting all other points as background.
Clicks, targets, and scoring are therefore the same for every method, and they replace the click samplers of the original papers and the voxel-level scoring of SNAP.

\input{tables/promptable_inventory}
\boldparagraph{Datasets and targets.}
Table~\ref{tab:promptable_inventory} lists the evaluated scenes and targets.
Indoor targets exclude wall, floor, and ceiling, and ScanNet~\cite{dai2017scannet} targets are set to its 20 benchmark classes.
The S3DIS~\cite{armeni2016s3dis} and KITTI-360~\cite{liao2022kitti360} crops are those of AGILE3D~\cite{yue2024agile3d}.
The KITTI-360 static full clouds accumulate the static points of each official validation window, and the single scans are the scans within these windows.
Both target the ten human and vehicle classes.
Single-scan targets are reconstructed: KITTI-360 labels are transferred from the accumulated clouds by nearest-neighbor matching, and Waymo~\cite{sun2020waymo} targets are the points inside each 3D box that carry a compatible semantic label.

\boldparagraph{Training data.}
SNAP-C~\cite{gupta2026snap} trains on indoor scenes and on outdoor LiDAR that includes SemanticKITTI, which shares its city and sensor type with KITTI-360.
Point-SAM~\cite{zhou2024pointsam} combines object datasets with ScanNet200, and Easy3D~\cite{simonelli2025easy3d} trains on ScanNet40.
Our mixture (Table~\ref{tab:training_data_stats}) contains the training scenes of ScanNet and ScanNet++ and none of the driving datasets of SNAP.

\boldparagraph{Qualitative comparison.}
Figure~\ref{fig:promptable_comparison} compares the predicted masks.
In the ScanNet++ rooms, the other methods leave large erroneous regions on tables, beds, and walls, and \ours smaller ones.
Outdoors, Point-SAM and Easy3D miss most targets.
SNAP-C recovers most targets of the Waymo scan, but only \ours separates most forest trees.

\boldparagraph{Runtime.}
We time \ours on the 50 ScanNet++ validation scenes, which average 1.51M points, on one H100 GPU.
Scene encoding sums the forward passes over all voxelized fragments of a scene, which together cover every point.
Clicks are decoded one at a time on the stored features.
Automatic segmentation uses 4,096 seeds and includes the encoding.
Data loading and preprocessing are excluded.

%% file: figures/fig_promptable_comparison.tex
\begin{figure*}[t]
\centering
\includegraphics[width=\textwidth]{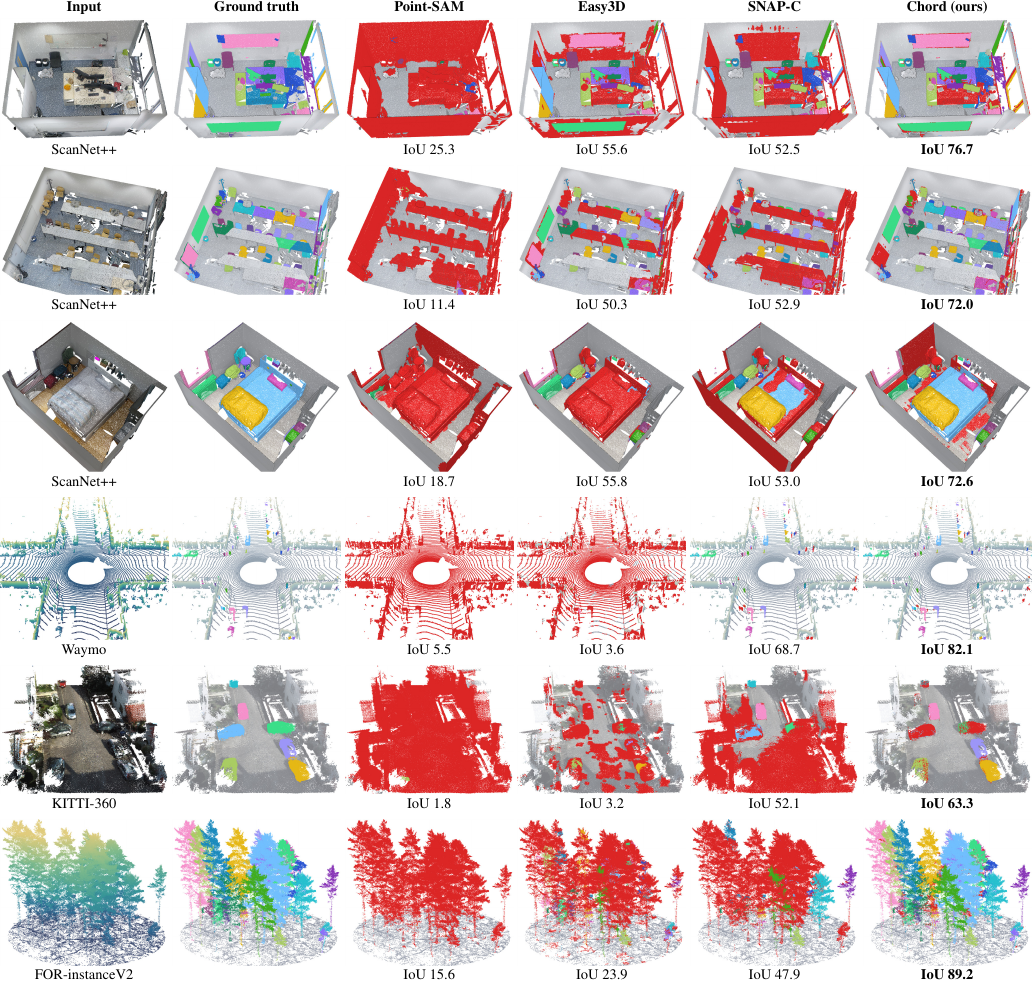}
\caption{\textbf{Qualitative comparison of promptable 3D instance segmentation.}
Red~(\textcolor[HTML]{DC2626}{\rule{1.2ex}{1.2ex}}) marks segmentation errors, the points that at least one mask misses or wrongly includes.
Other points inside a predicted mask take the color of its target.
We show three ScanNet++ validation scenes, the center of a Waymo validation scan, a stretch of a KITTI-360 static validation window, and a FOR-instanceV2 test scene, with one click per target shared by all methods.
Numbers give the object-average IoU@1 (\%) over all targets of the scene.
With the same clicks, \ours leaves fewer errors in these examples.
\mbox{\textit{Best viewed in color and zoomed in.}}}
\label{fig:promptable_comparison}
\end{figure*}

%% file: tables/promptable_inventory.tex
\begin{table}[t]
\centering
\small
\setlength{\tabcolsep}{2pt}
\begin{tabular*}{\exptablewidth}{@{\extracolsep{\fill}}llrr@{}}
\toprule
Dataset / split & Input & Scenes & Targets \\
\midrule
ScanNet20 val & Full & 312 & 4,364 \\
ScanNet++ val & Full & 50 & 3,011 \\
S3DIS Area 5 & Crops & 1,845 & 1,845 \\
S3DIS Area 5 & Full & 68 & 1,861 \\
KITTI-360 (AGILE3D) & Crops & 3,421 & 3,421 \\
KITTI-360 val windows & Static full & 61 & 1,228 \\
KITTI-360 val windows & Single scan & 13,446 & 107,194 \\
Waymo val & Single scan & 5,976 & 243,898 \\
\bottomrule
\end{tabular*}
\caption{\textbf{Promptable segmentation evaluation coverage.}
All methods are evaluated on all of these scenes with the same targets.}
\label{tab:promptable_inventory}
\end{table}

%% file: supp/C_evaluation_details/C_2_forest_instance.tex
\subsection{Individual tree segmentation}
\label{sec:supp-forest}
We compare the full model with ForestFormer3D~\cite{xiang2025forestformer3d} on the 29 test scenes of FOR-instanceV2, using its released checkpoint.
Predictions are scored at the original points.
A prediction matches a tree at IoU $\geq0.5$, and precision, recall, and F1 are pooled over all scenes.
Coverage averages the best prediction IoU of every tree within a scene and then over scenes.
Our scorer reproduces the official evaluator on all 29 scenes.
Both methods are scored from their instance masks alone, without a predicted ground label, and ForestFormer3D keeps its own tree-aware query selection.

\boldparagraph{Inference.}
\ours processes $16\times16$\,m tiles with a stride of 8\,m.
For each tile, it averages the features computed from inputs voxelized at 20\,cm and at 10\,cm and decodes once, with up to 16,384 prompts.
For scenes whose predicted trees have a median height below 5.5\,m, it uses the 10\,cm input alone with four rotations about the vertical axis.
Proposals from overlapping tiles are merged, and unassigned points more than 0.8\,m above the estimated terrain then join the nearest tree within 0.3\,m.
The input is positions with estimated normals and zero color, whereas ForestFormer3D takes positions in its released cylinders of 16\,m radius.

\boldparagraph{Model size.}
ForestFormer3D has 17.50M parameters in total, of which 6.54M are in its query decoder.
Our instance head has 2.80M parameters.

%% file: supp/C_evaluation_details/C_3_open_vocab_semseg.tex
\subsection{Open-vocabulary semantic segmentation}
\label{sec:supp-open-vocab}
\input{figures/fig_open_vocab_comparison}
We evaluate GS inputs on the validation sets of ScanNet200~\cite{rozenberszki2022scannet200} (312 scenes) and ScanNet++~\cite{yeshwanth2023scannetpp} (50 scenes), and on the test sets of Matterport3D~\cite{chang2017matterport3d} (370 regions) and InteriorGS~\cite{miao2026towards} (100 scenes).
Matterport3D uses the NYU160 label set.
The language head uses the selector head of Sec.~\ref{sec:supp-selector}.
Its features are compared with the SigLIP~2 text embeddings of the class names, and the resulting labels are propagated to the annotated points by nearest-neighbor voting.
We report foreground mIoU, which excludes wall, floor, and ceiling and averages over the classes present in the ground truth.
Baseline values are taken from Chorus~\cite{li2026chorus}.
The full model is trained on the 17 sources of Sec.~\ref{sec:supp_training_data}, which include InteriorGS, and the three-source model on ScanNet, ScanNet++, and Matterport3D.

\boldparagraph{Refinement with instance masks.}
On ScanNet++, Matterport3D, and InteriorGS, masks from the instance head refine the predicted labels.
Automatic segmentation first produces class-agnostic masks for the scene.
For each mask with a quality score of at least 0.5, we average the class probabilities of its points.
Each point of the mask then mixes its own probabilities with this average, using a weight of at most 0.5, and takes the most likely class.
Points outside all masks keep their prediction, and no ground truth is involved.
The language and instance heads each use their own checkpoint of the same training run, selected during training.

\boldparagraph{Qualitative comparison.}
Figure~\ref{fig:open_vocab_comparison} compares the full model with the released Chorus checkpoint on InteriorGS test scenes, with free-text queries in place of class names.
For each free-text query, we segment the Gaussians whose language feature is closer to its text embedding than to that of each canonical phrase of LERF~\cite{kerr2023lerf} (``object'', ``things'', ``stuff'', ``texture'').
We apply this rule per Gaussian and measure IoU with the annotated objects of the matching classes over all Gaussians.

%% file: figures/fig_open_vocab_comparison.tex
\begin{figure*}[t]
\centering
\includegraphics[width=\textwidth]{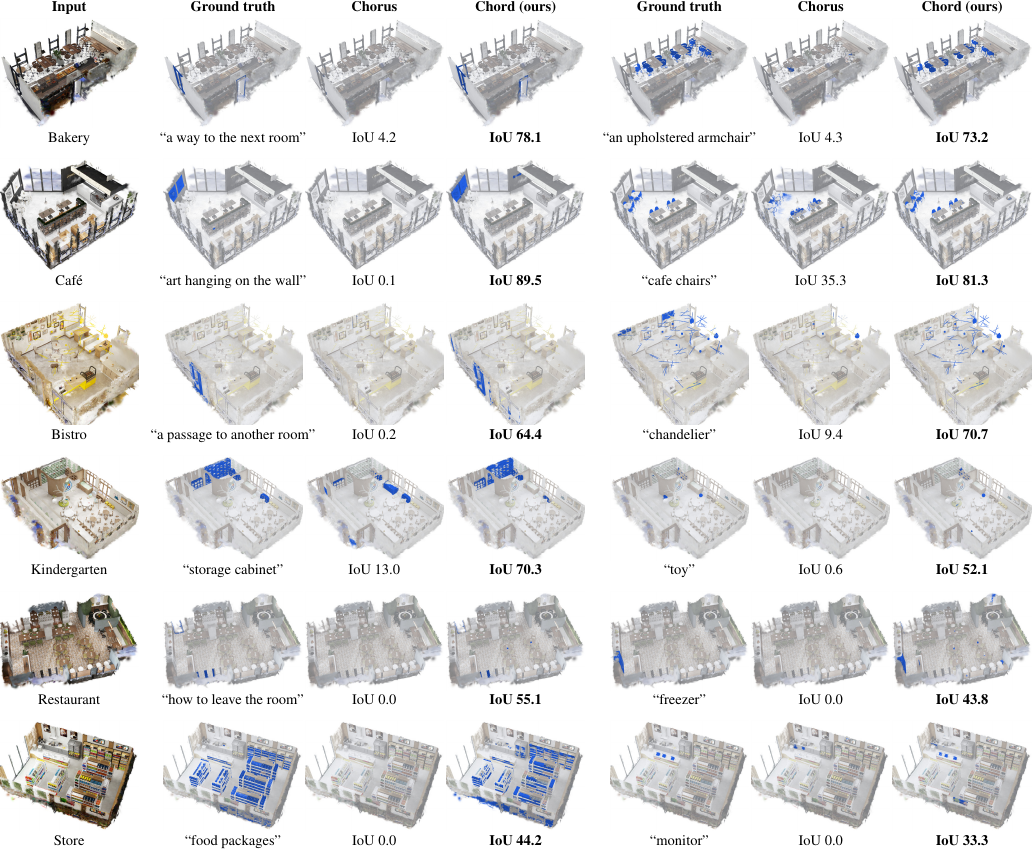}
\caption{\textbf{Qualitative comparison of open-vocabulary segmentation.}
Blue~(\textcolor[HTML]{2563EB}{\rule{1.2ex}{1.2ex}}) marks the Gaussians that each model segments for the free-text query, and the ground truth shows the annotated objects of the matching classes.
Each InteriorGS test scene is shown with two free-text queries in place of class names.
Numbers give the IoU (\%) with the ground truth over all Gaussians of the scene. \ours segments the matching objects more completely than Chorus in these examples.
\mbox{\textit{Best viewed in color and zoomed in.}}}
\label{fig:open_vocab_comparison}
\end{figure*}

%% file: supp/C_evaluation_details/C_4_encoder_transfer.tex
\subsection{Encoder transfer to instance segmentation}
\label{sec:supp-encoder-transfer}
Only the weights of the common encoder are transferred, and all downstream modules start from scratch.
Every run trains on the training split of its benchmark, and we report the checkpoint with the best validation AP$_{50}$.
\ours starts from the ScanNet model, except for SPFormer on ScanNet++, which starts from the full model (Table~\ref{tab:supp_models}).

\boldparagraph{SPFormer.}
SPFormer~\cite{sun2023spformer} finetunes the encoder and the segmentation head together.
Chorus and \ours pass the concatenated stage features through a 256-channel neck, and Volt-B uses its own output features.
For Utonia, we use the concatenated features directly, which performed better than adding the neck.
For reference, the Volt paper reports 49.00 AP$_{50}$ on ScanNet200 for Volt-S~\cite{yilmaz2026volt}.

\boldparagraph{PointGroup.}
Linear probing freezes the encoder and trains the semantic and offset heads of PointGroup~\cite{jiang2020pointgroup} on the features of all five stages.
Decoder probing adds a trainable point decoder, and finetuning also updates the encoder.
The PointINS scores are taken from Table~1 of its paper, except for ScanNet linear probing, where we use the stronger joint-indoor result of its Table~4~\cite{yang2026pointins}.
PointINS pretrains without labels and probes three encoder stages, whereas \ours pretrains with instance annotations and probes five.

%% file: supp/C_evaluation_details/C_5_data_efficiency.tex
\subsection{Data-efficient semantic segmentation}
\label{sec:supp-data-efficiency}
We follow the ScanNet data-efficient benchmark~\cite{hou2021csc} for 20-class semantic segmentation.
The limited-scene settings train on 1\%, 5\%, 10\%, or 20\% of the training scenes, which are 12, 60, 120, and 240 scenes.
The limited-annotation settings train on all 1,201 scenes with 20, 50, 100, or 200 labeled points per scene.
\ours transfers the common encoder of the ScanNet model.
Linear probing freezes the encoder and trains a linear classifier on the concatenated stage features.
Finetuning also adapts the encoder, through low-rank adapters~\cite{hu2021lora} of rank 8 in its attention layers, and trains the same linear classifier.
We keep the data transforms, 2\,cm voxelization, losses, and optimizer of the corresponding Chorus experiments~\cite{li2026chorus}.
We report the mIoU of the best validation checkpoint on the 312 validation scenes, with the standard 13-view test-time augmentation.

%% file: supp/C_evaluation_details/C_6_scenefun3d_transfer.tex
\subsection{Functionality segmentation}
\label{sec:supp-scenefun3d}
We evaluate on SceneFun3D~\cite{delitzas2024scenefun3d}, with 200 scenes for finetuning and 30 validation scenes across nine affordance categories.
Inputs are point clouds with color and estimated normals, voxelized at 1\,cm, and each encoder keeps its own color normalization.
\ours transfers the common encoder of the full model.
\ours, Utonia, and Chorus use newly initialized necks and affordance classifiers.
Volt-B starts from its released ScanNet200 semantic segmentation model, keeping its decoder and replacing the classifier.

We finetune each encoder together with its downstream modules, using the augmentation and semantic losses of Volt~\cite{yilmaz2026volt}.
All methods train for 20,000 updates with the same seed and keep an exponential moving average (EMA) of the weights.
We evaluate the EMA checkpoint with the highest validation mIoU.
Following the inference pipeline of Volt, predictions from 13 augmented views are combined, and points are then grouped into instances by connected components on a kNN graph within each class.

%% file: supp/C_evaluation_details/C_7_video3d.tex
\subsection{3D vision-language understanding}
\label{sec:supp-video3d}
The downstream integration of Utonia is not fully released, so all encoders use our shared implementation.
Every run starts from LLaVA-Video-7B-Qwen2 and trains for one epoch on the five-task mixture of Video-3D LLM~\cite{zheng2025video3dllm}, with 32 uniformly sampled frames and an effective batch size of 16.
The language model, image encoder, projector, and point adapter are finetuned, while the point encoder stays frozen.
The learning rate is $10^{-5}$ for the language model and projector and $2\times10^{-6}$ for the image encoder, with cosine decay and 3\% warm-up.

Depth at the image-patch centers gives the point positions, with color from the same locations and zero normals.
All frames are encoded jointly after 1\,cm voxelization.
The hierarchical point features are restored to patch order, passed through a two-layer adapter, and added to the SigLIP features.
Patches with invalid depth receive no added feature.
All encoders use the same adapter design.

\ours uses the frozen common encoder of the three-source model, and Chorus uses its released point-cloud variant.
Training uses ground-truth object candidates, and evaluation uses the Mask3D~\cite{schult2023mask3d} proposals provided by LEO~\cite{huang2024leo}.
ScanRefer, Multi3DRefer, Scan2Cap, and ScanQA are evaluated on their validation splits, and SQA3D on its test split.

%% file: supp/C_evaluation_details/C_8_ablation_studies.tex
\subsection{Ablation studies}
\label{sec:supp-ablations}
All ablation runs train on the full ScanNet++ training split, with the common encoder initialized from Utonia except in the run trained from scratch.
Compared with the joint training stage, every ablation run draws 1,000 ScanNet++ chunks per data epoch instead of 3,000, and a training epoch spans four data epochs instead of six.
In the data ablation, each added source contributes the same number of chunks, so the exposure to ScanNet++ stays fixed.
Language results are evaluated without the mask refinement of Sec.~\ref{sec:supp-open-vocab}, and instance results use automatic segmentation.
Each head is evaluated with its own validation-selected checkpoint.
The language and visual run B1 removes the instance head and its losses, while its visual GS-to-PC transfer still uses instance annotations as groups.

\input{tables/supp_instance_context}
\boldparagraph{Context levels of the instance decoder.}
We also compare coarse context from the two deepest encoder stages (H2) with context from the deepest stage alone (H3).
Both runs use instance-only training without quality prediction.
Table~\ref{tab:supp_instance_context} shows that context from two stages improves GS/PC AP$_{50}$ by 3.2/2.9\%.

%% file: tables/supp_instance_context.tex
\begin{table}[t]
\centering
\small
\setlength{\tabcolsep}{2pt}
\begin{tabular*}{\exptablewidthsmall}{@{\extracolsep{\fill}}llcc@{}}
\toprule
\multirow{2}{*}{Run} & \multirow{2}{*}{Decoder context} & \multicolumn{2}{c}{AP$_{50}$} \\
& & GS & PC \\
\midrule
H3 & Deepest stage only & 42.8 & 43.0 \\
H2 & Two deepest stages & \textbf{46.0} & \textbf{45.9} \\
\bottomrule
\end{tabular*}
\caption{\textbf{Context levels in the instance decoder.}
Context from the two deepest stages is better on both inputs.
ScanNet++ AP$_{50}$ (\%), instance-only training without quality prediction.}
\label{tab:supp_instance_context}
\end{table}

%% file: supp/C_evaluation_details/C_9_rotation_robustness.tex
\subsection{Rotation robustness}
\label{sec:supp-rotation}
We apply one rotation per scene, sampled uniformly from $\mathrm{SO}(3)$ with a fixed seed and shared by all encoders.
The language evaluation on the rotated GS inputs follows the protocol of Sec.~\ref{sec:supp-open-vocab}, including the mask refinement.

Retrieval uses the features of all five encoder stages.
We compare the GS encoder of Chorus, the released Utonia encoder, and the common encoder of \ours without the Gaussian residual.
For each ground-truth instance with at least 20 points, we $\ell_2$-normalize the point features, average them, and normalize the resulting descriptor.
The descriptor of each upright instance queries the rotated instances of the same scene by cosine similarity.
We report R@1 and R@3, averaged over the instances of a scene and then over scenes.
The evaluation covers 10,357 instances in the 312 ScanNet200 validation scenes, 3,577 in the 50 ScanNet++ validation scenes, and 38,157 in the 100 InteriorGS test scenes.

%% file: supp/C_evaluation_details/C_10_agentic_instance.tex
\subsection{Agentic instance segmentation}
\label{sec:supp-agentic}
GPT-6 Astra in Codex and Claude Fable 5.2 in Claude Code, both with \emph{extra high} reasoning, segment the same 50 ScanNet++ validation point clouds.
The agents receive positions and colors only, with no labels, pretrained perception models, or precomputed features.
They write their own numerical and rendering tools to recover complete objects, including attached parts.
After a first inspection, an agent may refine its masks in up to three rounds, stopping early or requesting more views as needed.
Each agent row is one run, and its masks are fixed before they are scored against the ground truth.
Agent time runs from the start of the session to the delivery of the masks, and our time is that of automatic segmentation (Sec.~\ref{sec:supp-promptable-instance}).

The agents have no learned mask-quality predictor, so their confidences are heuristic.
Because AP depends on the confidence ranking, we report precision, recall, and F1 instead.
For \ours, we keep the masks with a predicted quality of at least 0.6.
Predictions and ground-truth instances are matched one to one at IoU $>0.50$, and the counts are pooled over scenes.
Scoring uses the original points and requires at least 20 points per instance.

%% file: supp/D_discussion_limitations.tex
\section{Discussion and limitations}
\label{sec:supp-discussion}
This section extends \arxivlink{sec:discussion}{the Limitations} of the main paper.
Beyond the points raised there, we share what we observed while building \ours and the open questions we see.

\boldparagraph{Learning across 3D formats.}
Sharing an encoder allows data in one format to contribute to features used by another.
In \arxivlink{tab:ablation_encoder}{the main-paper ablation}, removing the GS-specific stream reduced PC language performance, even though PC inference uses only the common encoder.
This suggests that retaining format-specific information during training can benefit a shared encoder.
GS and PC are both point-based, however, and we leave open how to use other representations, such as meshes with their faces and connections.

\boldparagraph{Learning explicit 3D grouping.}
Image foundation models already provide useful grouping cues, and instance annotations add an explicit target: which samples belong to the object that a prompt selects.
Our practical question was whether encoder features trained with this target would remain useful beyond the pretrained mask head.
The frozen-feature probes and transfer with new heads provide evidence of such reuse, and finetuning on functional parts extends it beyond whole objects.
Explicit grouping gave us a concrete way to bring 3D task supervision into shared pretraining.
Promptable instance segmentation is also scalable to train: it needs only instance IDs, so sources with different label sets can be combined.

\boldparagraph{The cost of lifted features.}
Precomputing lifted features made image foundation models straightforward to use as teachers.
It avoids running those models during every training iteration, but requires preparing, storing, and reading the lifted targets.
The cost grows with the number of scenes, supervised Gaussians, and teachers, and changing a teacher requires preparing new targets.
Reducing this cost is an important next step in scaling the use of image supervision.
More compact targets, fewer supervised locations, or computing selected targets during training are directions to explore.
Each changes the balance between storage, computation, and the amount of supervision.
The question is how to reduce these costs while retaining the useful knowledge the targets currently provide.

\boldparagraph{The limits of instance annotations.}
Class-agnostic training does not require semantic categories, but the sources still follow different annotation conventions.
A point on a cabinet handle can belong to the handle, the drawer, or the cabinet, depending on the intended grouping level, and a point prompt alone can leave this level ambiguous.
Source-conditioned heads help accommodate the available annotations, but do not make them consistent.
The annotations also differ in quality.
For InteriorGS, ARKitScenes, and the GS scenes of ScanNet, we derive instance labels from 3D bounding boxes (Sec.~\ref{sec:supp-data-prep}), and these sources provide 57\% of our GS instance annotations (Table~\ref{tab:training_data_stats}).
A box only approximates the shape of an object, so it can also enclose parts of neighboring objects and surfaces, which then take its label.
Cleaner and more consistent annotations are therefore a direct way to improve both the instance head and the shared encoder.

\boldparagraph{A shared 3D data engine.}
Our current mixture provides only whole-instance masks and lacks a shared hierarchy of objects and parts.
The SAM line of work, from SAM to SAM~3~\cite{kirillov2023sam,carion2025sam3}, offers a useful example of developing a model together with a data engine that produces and improves its annotations.
A shared 3D data engine could bring existing and newly collected sources under a common labeling policy, explicitly recording object--part relationships and which regions have been annotated.
Such a policy could keep several valid grouping levels for the same object instead of a single label per point. A model trained on such annotations could answer the same point prompt with a part, a whole object, or a group of objects.

\boldparagraph{Pretraining with other modalities.}
Learning from image foundation models has gradually changed how we think about 3D pretraining.
Utonia and VINO~\cite{zhang2026utonia,kruse2026vino} also draw on knowledge from image models, while Cosmos~3~\cite{nvidia2026cosmos3} brings understanding, generation, and action into a common multimodal framework.
In \ours, image knowledge supervises 3D pretraining, and the downstream vision-language model learns to use frozen 3D features.
These downstream objectives do not update the 3D encoder.
Pretraining jointly across 3D and other modalities would let such objectives, whether for understanding, generation, or action, shape the 3D representation itself.
They could influence which object properties and relations the encoder keeps, and 3D geometry and object structure could in turn inform what the multimodal model predicts and generates.
We see such multimodal pretraining as a central next step toward a \mbox{general-purpose} 3D encoder.

%% file: sec/8_acknowledgments.tex
\section*{Acknowledgments}
Yue Li is financially supported by TomTom, the University of Amsterdam, and the allowance from the Top consortia for Knowledge and Innovation (TKIs) from the Netherlands Ministry of Economic Affairs and Climate Policy.
This work used the Dutch national e-infrastructure with the support of the SURF Cooperative using grant no.~\mbox{NWO-2024.035}.
We acknowledge EuroHPC Joint Undertaking for awarding us access to JUPITER at the J\"ulich Supercomputing Centre, Germany (project ID \mbox{EHPC-DEV-2026D09-045}).

%% file: sec/7_llm_usage.tex
\section*{LLM Usage Statement}
We used ChatGPT and Claude to help with research discussions,
literature review, and writing revision. The code development is together with Codex. We also evaluated
Codex and Claude Code as agents in the reported agentic
instance segmentation comparison. We retain full responsibility
for the methods, implementation, results and
conclusions presented in this work.